\documentclass[conference]{IEEEtran}
\IEEEoverridecommandlockouts
\usepackage{cite}
\usepackage{amsmath,amssymb,amsfonts}
\usepackage{algorithmic}
\usepackage{graphicx}
\usepackage{textcomp}
\usepackage{xcolor}
\usepackage{multirow}
\usepackage{textcomp}
\usepackage{stfloats}
\usepackage[caption=false,font=footnotesize,labelfont=sf,textfont=sf]{subfig}
\usepackage{array}
\usepackage{url}
\usepackage[normalem]{ulem}
\usepackage{arydshln}
\usepackage[ruled,vlined,linesnumbered]{algorithm2e}
\usepackage{balance}
\SetKwInput{KwRequire}{Input}
\SetKwComment{tcc}{$\triangleright$~}{}
\SetCommentSty{normalfont}
\newcommand{\CommentR}{\tcc*[r]}
\def\BibTeX{{\rm B\kern-.05em{\sc i\kern-.025em b}\kern-.08em
    T\kern-.1667em\lower.7ex\hbox{E}\kern-.125emX}}
\begin{document}

\title{Bad Seeds to Faithful Images - Noise\\ Backstepping for Compositional T2I Alignment\\
\thanks{*Corresponding author.\\ This work has been submitted to the IEEE for possible publication. Copyright may be transferred without notice, after which this version may no longer be accessible.}
}

\author{\IEEEauthorblockN{Hasindu Dewasurendra}
\IEEEauthorblockA{\textit{Department of Information and Communication Engineering} \\
\textit{Chungbuk National University}\\
Chungju-si 28644, South Korea \\
hasindukd@gmail.com}
\and
\IEEEauthorblockN{Hyun-Soo Kang}
\IEEEauthorblockA{\textit{Department of Information and Communication Engineering} \\
\textit{Chungbuk National University}\\
Chungju-si 28644, South Korea \\
hskang@cbnu.ac.kr}
\and
\IEEEauthorblockN{Taejoon Kim*}
\IEEEauthorblockA{\textit{Department of Information and Communication Engineering} \\
\textit{Chungbuk National University}\\
Chungju-si 28644, South Korea \\
ktjcc@chungbuk.ac.kr}
}

\maketitle

\begin{abstract}
Text-to-image (T2I) synthesis has been revolutionized by diffusion models. However, state-of-the-art (SOTA) like Stable Diffusion still suffers from well-known alignment issues like subject mixing and subject neglect when composing from multi-subject prompts. While recent efforts aim to address these misalignment issues, they remain vulnerable to bad initial noise seeds. We propose ReSeed: a training-free pipeline that improves T2I alignment even under poor initializations, by explicitly modifying the initial latent representation. Alignment failures observed in multi-subject settings can be attributed to cross-attention overlap and inadequate subject semantics, both of which fundamentally stem from a poor initial noise. To this end, ReSeed performs spatial disentanglement on the initial latent to mitigate subject mixing. Our core insight is that diffusion models, despite sub-optimal seeds, can still reliably synthesize individual subjects and their attributes. Accordingly, we introduce a partial denoising scheme to generate early semantic features for individual subjects and attributes. By injecting representative features into the disentangled latent, ReSeed successfully guides the denoising process towards more faithful generations. Extensive experiments demonstrate the superiority of our method compared to existing SOTA approaches.
\end{abstract}


\section{Introduction}
\begin{figure}[!t]
\centering
\includegraphics[width=2.5in]{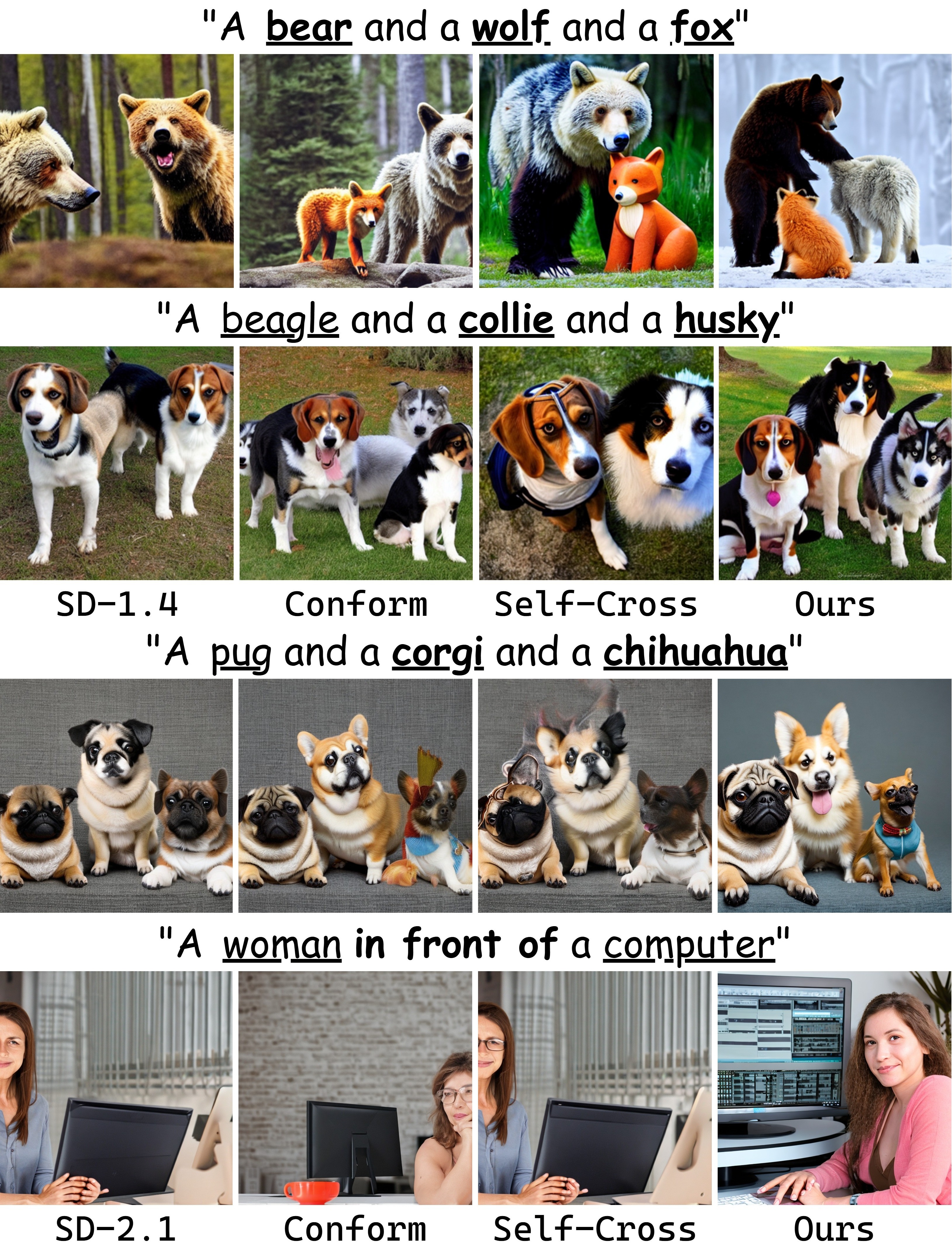}
\caption{ReSeed mitigates subject mixing, subject neglect, and other common T2I alignment failures in pre-trained SD models and existing SOTA methods \cite{meral2024conform, qiu2025self} through training-free optimization of the initial noise.}
\label{fig_1}
\end{figure}

Text-to-image (T2I) synthesis has achieved remarkable progress, driven by advances in diffusion models like Stable Diffusion (SD) \cite{rombach2022high, podell2023sdxl}. These models far outperform their predecessors like GANs \cite{tao2022df, liao2022text} in producing highly realistic and artistic images across different domains. Despite their strengths, diffusion models struggle to adhere to text prompts due to misalignment issues. Common failures including subject mixing \cite{qiu2025self}, subject neglect \cite{chefer2023attend, marioriyad2024attention}, and incorrect attribute binding, still persist in state-of-the-art (SOTA) models \cite{guo2024initno} as shown in Fig. \ref{fig_1}

Recent studies trace the causes of misalignment to the initial noise latent, underscoring its influence on the final output. Consequently, some methods mine for good seeds \cite{mao2024lottery, xu2025good}, or optimize the initial noise \cite{guo2024initno} for faithful generations. However, such favorable seeds are rare leaving most generations to sub-optimal alignment. Besides, extensive seed sampling is computationally expensive and generalizes poorly to compositions with similar subjects, attributes, or spatial relationships. Similarly, optimizing a denoising process with a bad seed is inherently challenging due to several underlying causes such as poor spatial layouts \cite{li2024enhancing, marioriyad2024attention} and inadequate attention scores \cite{guo2024initno}. Above all, these methods are limited by the biases of the text encoder e.g., CLIP \cite{radford2021learning}. As shown in previous studies \cite{abbasi2025clip, xie2025smartclip}, CLIP tends to prioritize early subjects and produce entangled representations when captions involve multiple subjects. This hinders the learning and rendering of distinct concepts in the prompt.

From a diffusion perspective, early denoising steps are known to suppress high-frequency noise while establishing the semantics of high-level concepts \cite{brack2023sega}; thus, multi-subject synthesis can be interpreted as the construction of a coherent scene from independently modeled subjects. This suggests that improving subject formation at the earliest denoising stage is crucial for T2I alignment. Guided by this insight, we propose ReSeed, a training-free framework that edits the initial noise latent to encourage faithful generation under multi-subject settings.

ReSeed operates through three complementary processes: (1) initial latent spatial disentanglement, (2) subject-aware partial denoising, and (3) semantic feature injection, designed to address subject mixing and subject neglect. Analysis of cross-attention maps reveals that subject mixing emerges as early as the first denoising timestep, as a result of overlapping attention regions. To mitigate this, ReSeed disentangles the initial latent by penalizing subjects that appear too close to one another based on the distance between their centers of mass. This optimizes the spatial arrangement before semantic information is passed.

\begin{figure}[!t]
\centering
\includegraphics[width=2.72in]{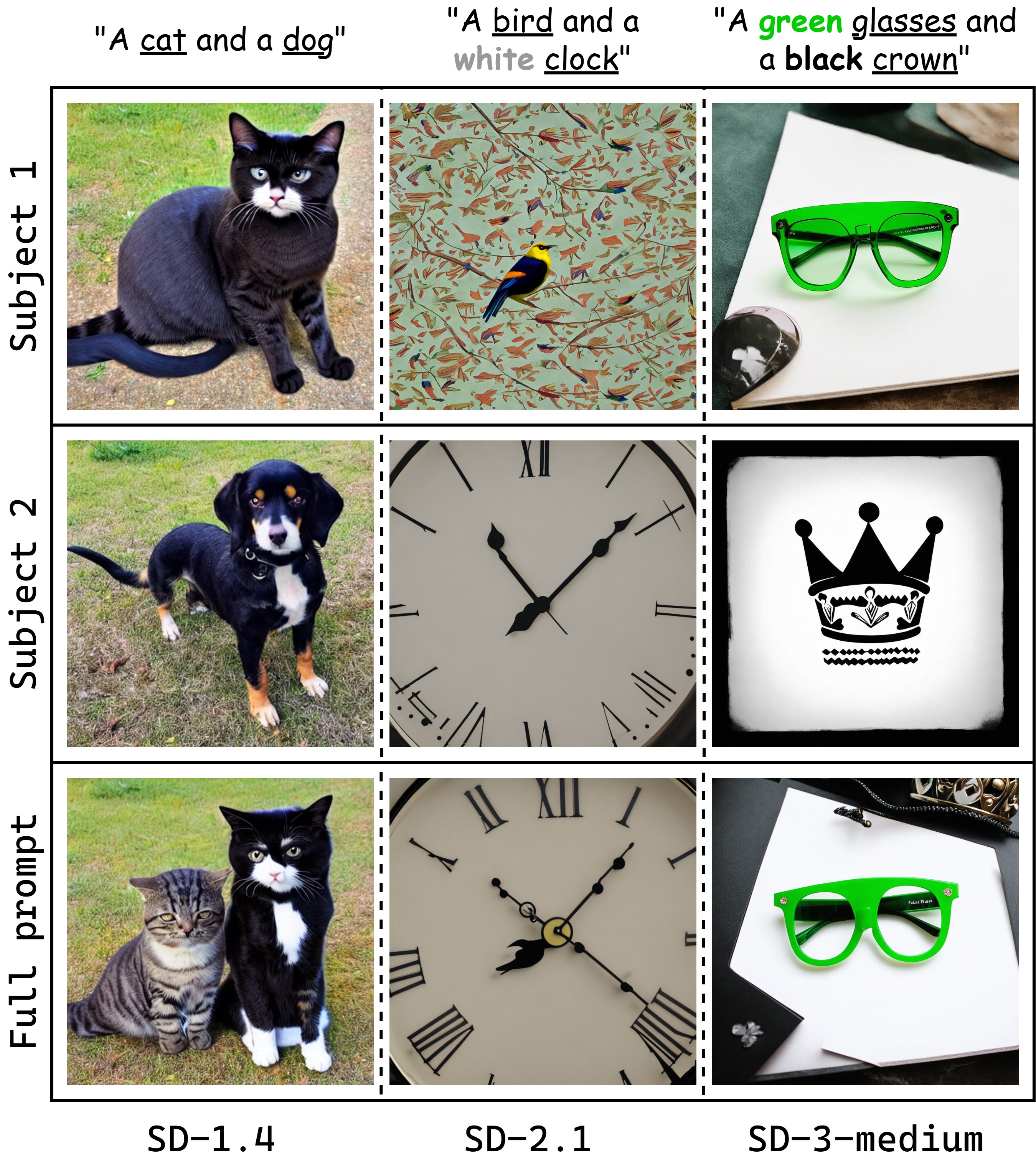}
\caption{Images generated from the same seed share semantic traits. While SD struggles to compose multi-subjects in a single prompt, it renders them when decomposed into individual \underline{subjects} and \textbf{attributes}.}
\label{fig_2}
\end{figure}

However, disentanglement alone fails to resolve two key issues: (1) insufficient semantic information in the latent, which leads to subject neglect, and (2) misrepresented semantics, where subjects with similar characteristics become mixed due to entangled text embeddings. Naïve latent editing often introduces artifacts, while fully generating and merging isolated subjects is computationally expensive. Empirically, diffusion models can reliably synthesize a single subject with its attributes, despite failing to generate them jointly under a multi-subject prompt (see Fig. \ref{fig_2}). Motivated by this observation, ReSeed leverages a subject-aware partial denoising strategy: each subject is partially denoised to extract characteristic semantic features, which are then injected back into the disentangled latent via semantic feature injection. This mitigates subject neglect and enhances subject fidelity. Interestingly, our findings show that good injections also lead to more accurate attribute binding.

The main contributions of this paper are summarized as follows:
\begin{itemize}
\item{This paper reframes T2I misalignment as a problem rooted in the initial noise latent. Specifically, subject mixing and subject neglect arise from cross-attention overlap and inadequate subject-specific semantics during the early stages of generation.}
\item{To address these limitations, a Center-of-Mass loss is introduced to promote subject disentanglement within the initial latent. In addition, a novel subject-aware partial denoising strategy combined with a semantic feature injection module is proposed to strengthen subject-specific semantics, thereby improving subject generation and compositional fidelity.}
\item{Extensive experiments and ablation studies are conducted against multiple strong baselines. The results demonstrate that the proposed method consistently improves text-image alignment across a diverse range of compositional settings. Moreover, ReSeed is a training-free, plug-and-play enhancement for existing diffusion-based T2I models.}
\end{itemize}

\section{Related Work}
\subsection{T2I Diffusion Models}
Diffusion models \cite{ho2020denoising, nichol2021improved, dhariwal2021diffusion} addressed the limitations of previous models in reproducing the variability of real images by modeling image distributions through a parameterized Markov chain. However, early diffusion models like denoising diffusion probabilistic models (DDPMs) \cite{ho2020denoising} struggled with poor T2I alignment and high computational requirements. The departure to latent space \cite{rombach2022high} along with efficient samplers and schedulers \cite{song2020denoising, xu2024semi, duan2023optimal} mitigated the latter shortcomings. Classifier guidance \cite{dhariwal2021diffusion} helped with T2I alignment by guiding the denoising process according to the class gradients of a classifier. Later, classifier-free guidance \cite{ho2022classifier} achieved similar performance using both conditional and unconditional diffusion models. Current models like SD-3 \cite{esser2024scaling} and DALL-E 3 \cite{betker2023improving} improve alignment by using multiple encoders for conditioning, but these models require retraining, which is costly and limits their application. Despite attempts like prompt engineering \cite{fan2024prompt, wang2024discrete, li2024promptist}, well-studied issues such as subject neglect, subject mixing, and incorrect attribute binding remain open challenges.

\begin{figure*}[t]
    \centering
    \includegraphics[scale=0.20]{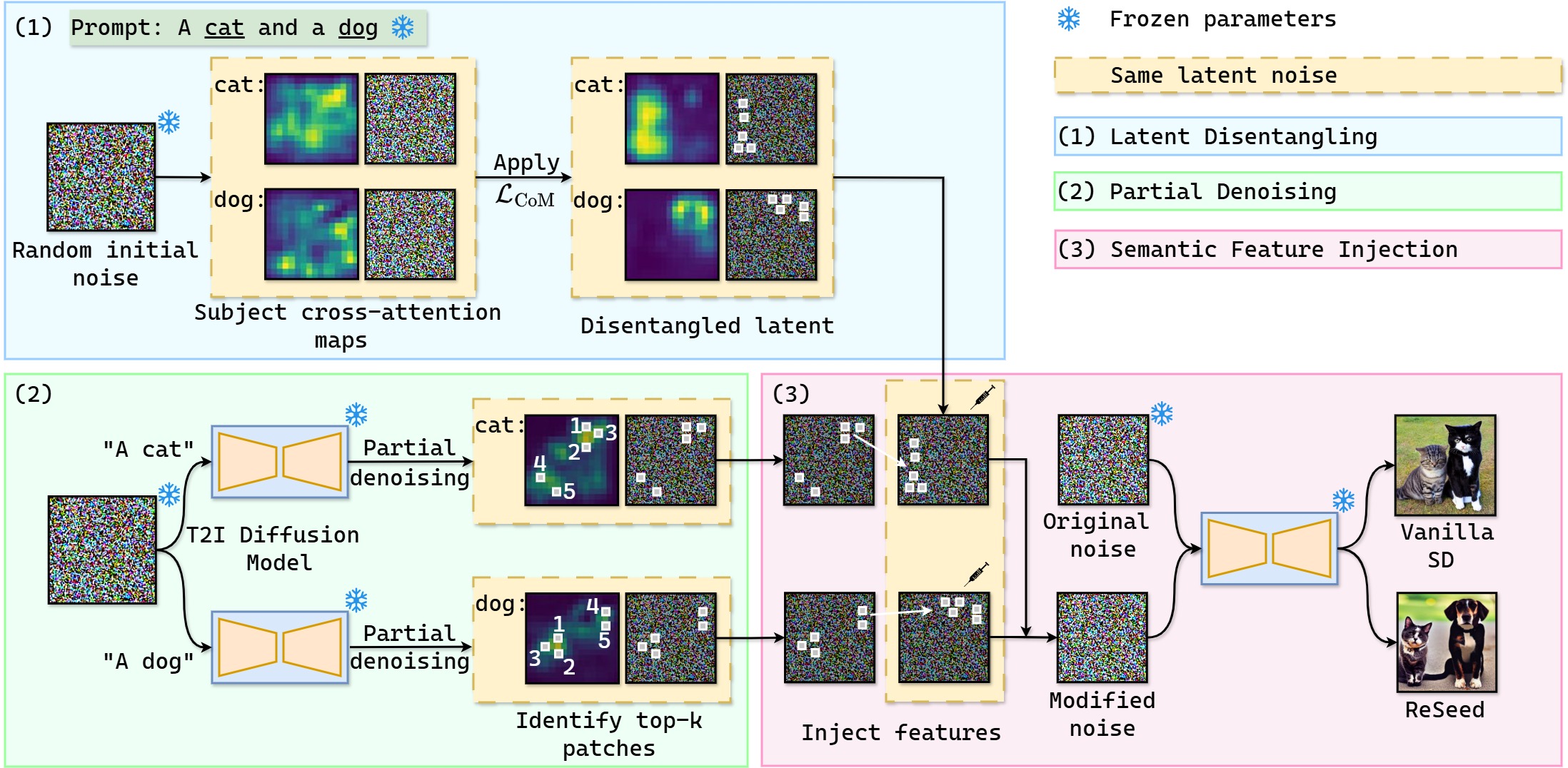}
    \caption{Overview of the ReSeed pipeline. ReSeed mitigates subject mixing and subject neglect by editing the initial noise in three stages. First, ReSeed performs \textbf{(1)} initial latent disentanglement (blue) to spatially isolate the subjects (e.g., cat-dog) into distinct regions of the latent. Concurrently, a \textbf{(2)} subject-aware partial denoising scheme (green) generates early semantic cues for each subject. From partially denoised latents, the top-$k$ features (top-$5$ in this case) are extracted and injected into disentangled latent through the \textbf{(3)} semantic feature injection module (red), as illustrated by the white patches. The resulting noise improves T2I alignment, even under poor initial noise.}
    \label{fig_3}
\end{figure*}

\subsection{Test-time Optimization}
An active field of study involves training-free methods, which manipulate the denoising process during inference to improve T2I alignment. Some approaches \cite{dahary2024yourself, feng2023layoutgpt, lian2023llm} use large language models (LLMs) and vision language models (VLMs) for layout supervision. While these approaches are effective in controlling a generation process, they rely on external knowledge and often fail to resolve core issues like subject neglect and attribute binding. Other works avoid external supervision, e.g., Composable Diffusion \cite{liu2022compositional} composes models via a product-of-experts, but scales poorly with prompt complexity. Methods like Attend-and-Excite \cite{chefer2023attend}, MaskDiffusion \cite{zhou2025maskdiffusion}, CONFORM \cite{meral2024conform}, and Self-Cross \cite{qiu2025self} leverage the attention maps to alleviate subject mixing and neglect. Yet, all these methods are confined by the number of inference steps. Moreover, they are vulnerable to bad initial seeds having poor generative properties. In contrast, ReSeed directly edits the initial noise, and can be paired with existing test-time approaches to further enhance the performance.

\subsection{Initial Noise Optimization}
Prevailing studies \cite{mao2023guided, samuel2024generating} show that different spatial locations within the initial noise exhibit biases toward generating specific content; accordingly, manipulating this noise allows for controllable image editing. For instance, \cite{everaert2024exploiting} balanced the low-frequency components in the noise sample to correct artifacts related to brightness. InitNO \cite{guo2024initno} optimized the noise for better semantic alignment. Other approaches \cite{mao2023guided} manipulate the latent for layout-guided synthesis and image repainting tasks. FIND \cite{chen2024find} introduced a policy optimization framework to shape its noise distribution towards a desired content. Additionally, the methods involving reliable seed mining \cite{li2024enhancing} have revealed strong correlations between the initial noise and generation fidelity, highlighting its critical role in diffusion models.

\section{Preliminaries}
\subsection{Text Guided Image Synthesis}
Text guidance in SD takes place in the cross-attention layers of the denoising U-Net \cite{ronneberger2015u}. The CLIP embeddings $\mathbf{c}=\{c_1, \dots, c_N\}$ of a text prompt with $N$ tokens $\mathbf{y}=\{y_1, \dots, y_N\}$ are projected to the keys $K$ and values $V$, while the intermediate latents $\mathbf{z}_t$ from the U-Net are projected to queries $Q$ as:
\begin{equation}
\label{eq1}
Q=W_Q\cdot z_t,\ K=W_K\cdot c,\ V=W_V\cdot c.
\end{equation}
Given a pre-trained network with parameters $W$, the cross-attention map is computed as the scaled dot product between $Q$ and $K$:
\begin{equation}
\label{eq2}
\operatorname{Attention}(Q, K, V)=\operatorname{softmax}\left(\frac{Q K^T}{\sqrt{d}}\right) V,
\end{equation}
where $d$ is the number of channels. The cross-attention map for a token $y_i$ is denoted by $A_{\text{ca}}^{y_i}\in\mathbb{R}^{w/P\times h/P}$, where $w$ and $h$ are the latent width and height, respectively, and $P$ is the patch size. This map defines a distribution over $(w/P\times h/P)$ spatial patches, highlighting the regions of the latent that are attended by the token $y_i$. Hence, image regions with higher attention values share similar semantics with the token $y_i$. During the denoising process, these regions are reinforced through the injection of semantic features from $y_i$. Therefore, the content related to token $y_i$ tends to be synthesized at the regions with a high attention score.

While cross-attention maps interpret the attention from text tokens, the self-attention map $A_{\text{sa}}^{x,y}\in\mathbb{R}^{w/P\times h/P}$ models the relationships of a patch-$(x,y)$ with the rest of the patches. This is crucial for the generation of coherent structures in the final image.

\subsection{Attention-Based Guidance}
Attend-and-Excite \cite{chefer2023attend} addresses subject neglect by introducing a loss that forces each subject token to attend to at least one spatial location with a high attention score. Specifically, it penalizes the weakest maximum attention score across the subject token set $\mathcal{Y}$ as:
\begin{equation}
\label{eq3}
\mathcal{L}=\max _{y \in \mathcal{Y}} ~\bigl(1-\max _{x,y} \left(A_{\text{ca}}^y[x, y]\right)\bigl) .
\end{equation}

Self-Cross \cite{qiu2025self} extends this concept to mitigate subject mixing. It aggregates a self-attention map from patches that are strongly attended by a subject, and penalizes its overlap with other subjects’ cross-attention maps. For two subjects $y_1,\ y_2\in\mathcal{Y}$, the loss is:
\begin{equation}
\label{eq4}
\begin{aligned}
\sum_{x=1}^{w / P} \sum_{y=1}^{h / P} \min \left(A_{\mathrm{as}}^{y_1}[x, y], A_{\mathrm{ca}}^{y_2}[x, y]\right) + \\ \sum_{x=1}^{w / P} \sum_{y=1}^{h / P} \min \left(A_{\text{ca}}^{y_1}[x, y], A_{\text{as}}^{y_2}[x, y]\right),
\end{aligned}
\end{equation}
where $A_{\text{as}}^{y_1}$ is the aggregated self-attention map for $y_1$.

\section{ReSeed: Revisiting Seed Initialization}
Fig. \ref{fig_3} presents an overview of the proposed ReSeed pipeline. This section details the design of its core components: initial latent disentanglement (Sec. \ref{sec1}), subject-aware partial denoising (Sec. \ref{sec2}), and semantic feature injection (Sec. \ref{sec3}).

\begin{figure*}[!t]
\centering
\subfloat[An example of subject mixing due to overlapping attention regions in the initial latent.]{\includegraphics[width=3in]{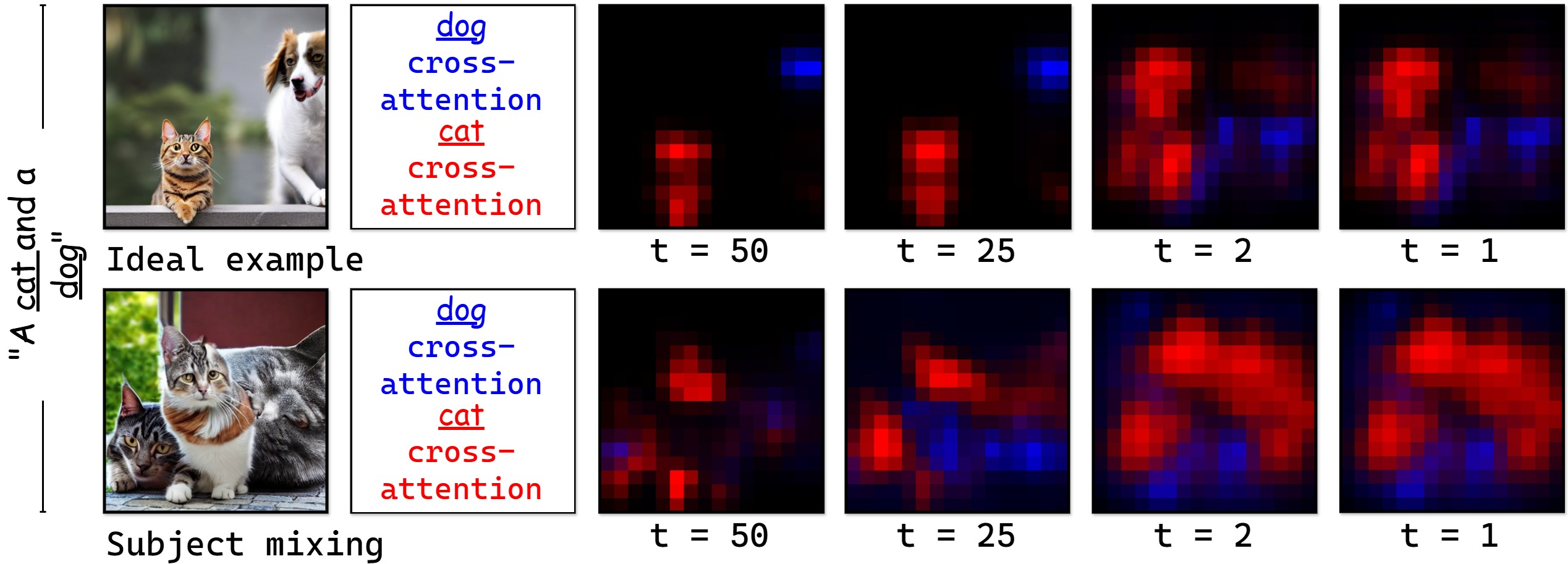}%
\label{fig_first_case}}
\hfil
\subfloat[An example of subject neglect caused by insufficient semantic features in the initial latent.]{\includegraphics[width=3in]{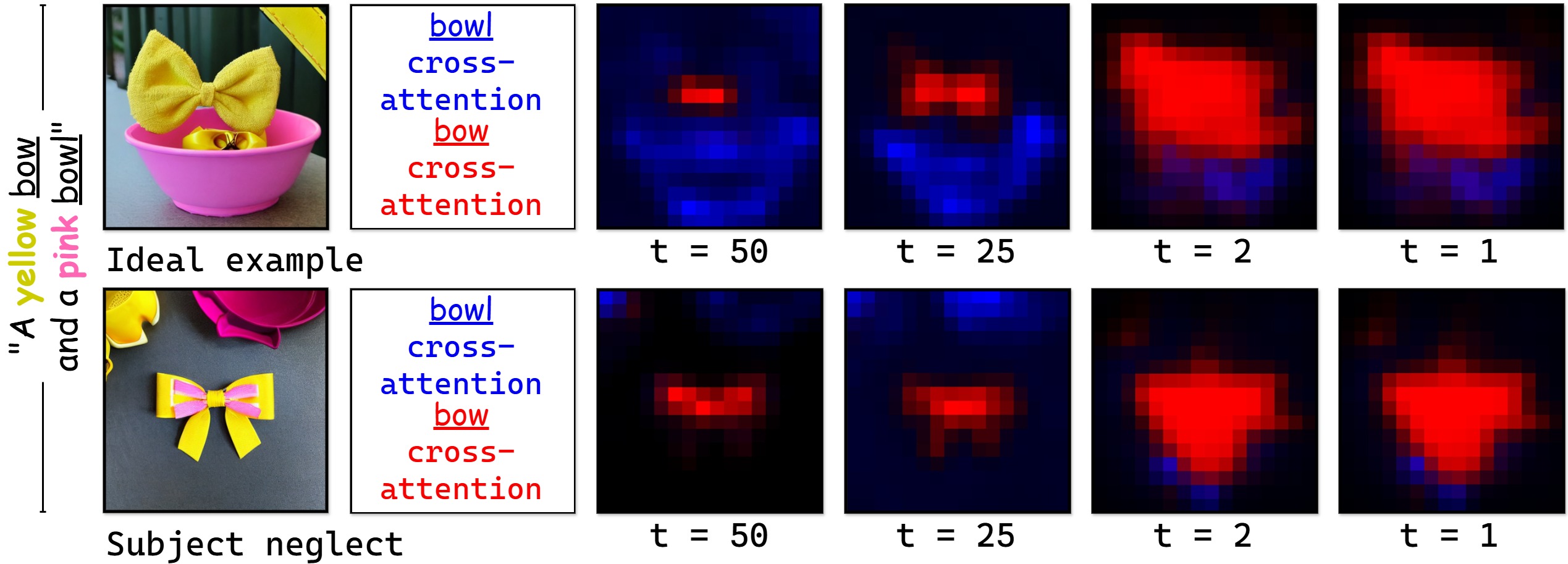}%
\label{fig_second_case}}
\caption{Cross-attention maps of SD failure cases. In both cases, failures in the final image can be traced back to the attention patterns in the early denoising timesteps.}
\label{fig_4}
\end{figure*}

\subsection{Initial Latent Disentanglement}\label{sec1}
Recent studies \cite{marioriyad2024attention, bao2024separate} identify attention overlap between subjects as a leading cause of subject mixing in diffusion models. While quantifying this overlap is challenging, cross-attention maps provide insight for analyzing and mitigating this issue. We aggregate the attention maps with a $(w/P\times h/P)$ resolution to obtain token-specific attention maps, $A_{\text{ca}}\in\mathbb{R}^{w/P\times h/P\times N}$. Following \cite{chefer2023attend}, we discard the attention to a $\langle SOT \rangle$ token and reweigh the scores for the remaining tokens using a Softmax operation to obtain the final attention maps.

Fig. \ref{fig_4} visualizes the cross-attention maps of subjects at different denoising stages. Notice the overlapping attention regions often emerge from early timesteps (see Fig. \ref{fig_4}(a)). Notably, well-defined spatial layouts in the initial noise leads to distinct subject representations in the final image. In contrast, poorly separated subjects tend to merge during denoising, leading to subject mixing. Inspired by \cite{marioriyad2024attention}, ReSeed leverages a Center-of-Mass (CoM) loss to penalize early attention overlap between subjects. The CoM loss can be formulated for two subject tokens $y_i$ and $y_j$ and their corresponding attention maps $A_{\text{ca}}^{y_i}$ and $A_{\text{ca}}^{y_j}$  as follows:
\begin{equation}
\label{eq5}
\begin{aligned}
\mathcal{L}_{\operatorname{CoM}}\left(A_{\text{ca}}^{y_i}, A_{\text{ca}}^{y_j}\right)=-\left\|\operatorname{CoM}\left(A_{\text{ca}}^{y_i}\right)-\operatorname{CoM}\left(A_{\text{ca}}^{y_j}\right)\right\|_2^2, \\ 
\operatorname{CoM}\left(A_{\text{ca}}\right)=\Bigl(\sum_{x=1}^{w / P} \sum_{y=1}^{h / P} x \cdot A_{\text{ca}}[x, y], \sum_{x=1}^{w / P} \sum_{y=1}^{h / P} y \cdot A_{\text{ca}}[x, y]\Bigl)
\end{aligned}
\end{equation}
Specifically, this loss is applied over the initial latent $\mathbf{z}_T\sim\mathcal{N}(0,1)$, at the first denoising step to obtain the disentangled latent ${\widetilde{\mathbf{z}}}_T$. Using a predefined loss threshold is ineffective to accommodate diverse prompts, particularly when similar subjects require stronger disentanglement than others. Therefore, we apply the CoM loss for a fixed number of iterations in our experiments. Note that the CoM loss can be naturally extended to three or more subject synthesis tasks. For additional details, please refer to the supplementary materials.

\subsection{Subject-Aware Partial Denoising}\label{sec2}
Vanilla SD often fails to generate multi-subject compositions. Still, it reliably generates individual subjects given the same noise seed. This suggests that the initial noise contains sufficient information to synthesize individual subjects, but lacks the semantics necessary to compose multi-subject scenes. The cross-attention layers in SD guide this composition by injecting token semantics into noise regions that already exhibit strong activations to synthesize subjects. However, when the initial latent lacks such regions i.e., semantics for a given subject, that subject is neglected. Hence, subject neglect can be attributed to the lack of its representative features in the initial latent as depicted in Fig. \ref{fig_4}(b). Based on this insight, we inject the latent with characteristic semantics extracted from each subject token, while adhering to the learned SD distribution.

\begin{figure*}[!t]
    \centering
    \includegraphics[scale=0.06]{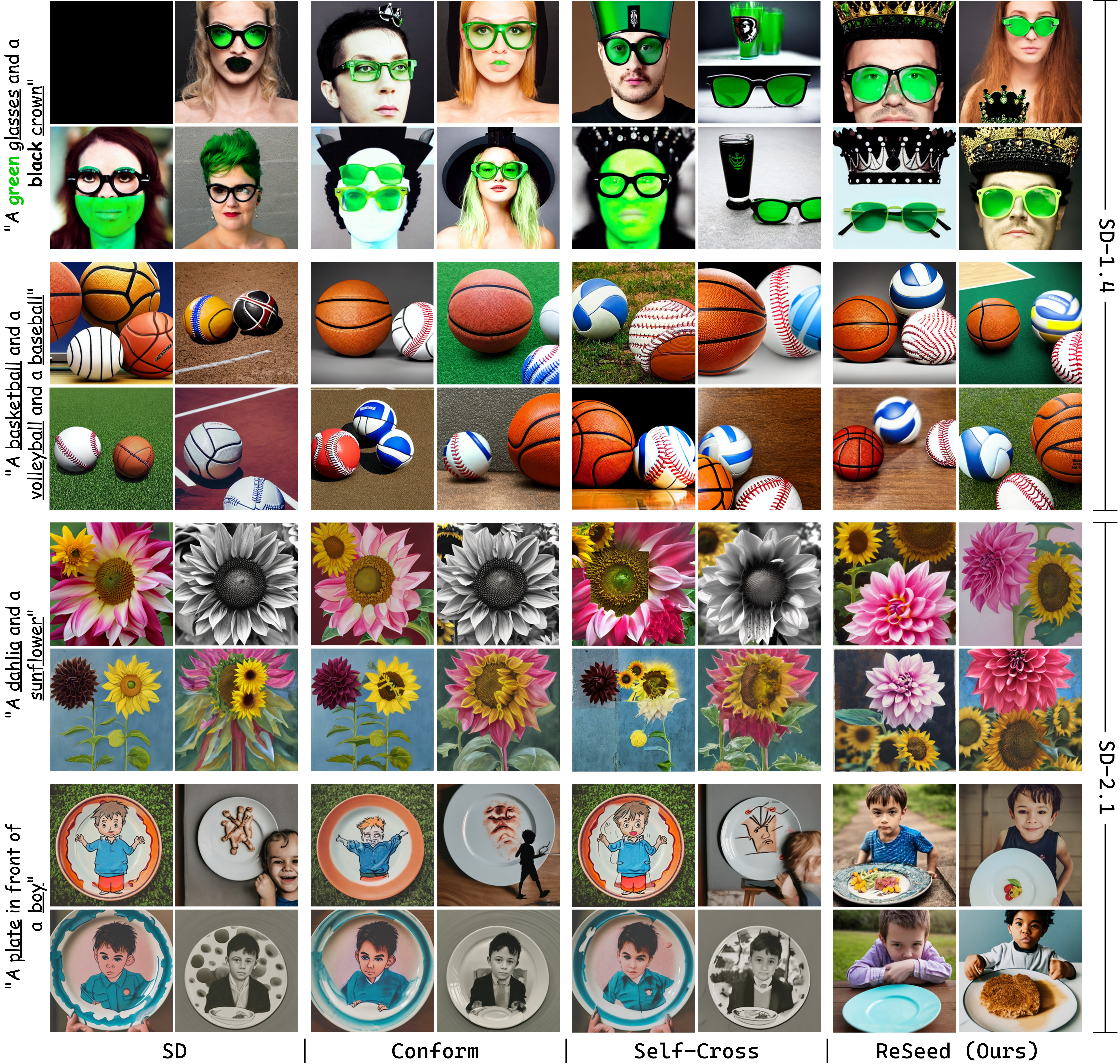}
    \caption{Qualitative comparison between ReSeed, vanilla SD, Conform \cite{meral2024conform}, and Self-Cross \cite{qiu2025self}. For each prompt, four images per method are generated using the same set of random seeds. Subject tokens are \underline{underlined}, and attributes are shown in \textbf{color}.}
    \label{fig_5}
\end{figure*}

Naïve latent editing risks deviating from the standard Gaussian prior. Instead, ReSeed employs a novel subject-aware partial denoising scheme. Given a shared initial latent $\mathbf{z}_T$, the input prompt is decomposed into constituent subjects and their attributes. For instance, the prompt “\textit{a green glasses and a black crown}” can be decomposed to “\textit{green glasses}” and “\textit{black crown}”. Using a pretrained SD and the same noise schedule, ReSeed then generates partially denoised latents ($\mathbf{z}_t^{y_i}, \mathbf{z}_t^{y_j}$) that are independently conditioned on the subject embeddings ($y_i, y_j$) as:
\begin{equation}
\label{eq6}
\mathbf{z}_t^{y_i}\gets{\rm SD}_{T\rightarrow t}(\mathbf{z}_T,y_i),\ \mathbf{z}_t^{y_j}\gets{\rm SD}_{T\rightarrow t}(\mathbf{z}_T,y_j).
\end{equation}
Early denoising steps focus on perceptual compression i.e., removing high-frequency noise while learning semantic variation. Therefore, these latents retain proximity to the original noise while revealing early semantics of the corresponding subjects.

\subsection{Semantic Feature Injection}\label{sec3}
Given the disentangled latent ${\widetilde{\mathbf{z}}}_T$ characterized by non-overlapping attention regions, and the partially denoised latents $\mathbf{z}_t^{y_i}, \mathbf{z}_t^{y_j}$ encoding early semantic cues, ReSeed enhances the subject semantics in ${\widetilde{\mathbf{z}}}_T$ by explicitly injecting representative features from $\mathbf{z}_t^{y_i}, \mathbf{z}_t^{y_j}$. For simplicity, we describe the procedure for a single subject; for multi-subject prompts, it can be applied independently to each subject.

The cross-attention map of a subject token $y_i$ is used to select the top-$k$ patches with the highest attention scores.
Specifically, $\mathcal{T}^{\text{D}}=\{\text{{p}}_{1}^{\text{D}}, \text{{p}}_{2}^{\text{D}}, \dots, \text{{p}}_{k}^{\text{D}}\}$ and $\mathcal{T}^{\text{L}}=\{\text{{p}}_{1}^{\text{L}}, \text{{p}}_{2}^{\text{L}}, \dots, \text{{p}}_{k}^{\text{L}}\}$ are the descending ordered top-$k$ patch sets for ${\widetilde{\mathbf{z}}}_T$ and $\mathbf{z}_t^{y_i}$, respectively. Patches with the same rank in $\mathcal{T}^{\text{D}}$ and $\mathcal{T}^{\text{L}}$ are then paired to form a replacement set $\mathcal{R}$ as follows:
\begin{equation}
\label{eq7}
\mathcal{R}=\bigl\{[\text{{p}}_{i}^{\text{D}}, \text{{p}}_{i}^{\text{L}}] \mid i \in \{1, \dots, k\}\bigl\}.
\end{equation}

\begin{figure}[!t]
\centering
\includegraphics[width=\columnwidth]{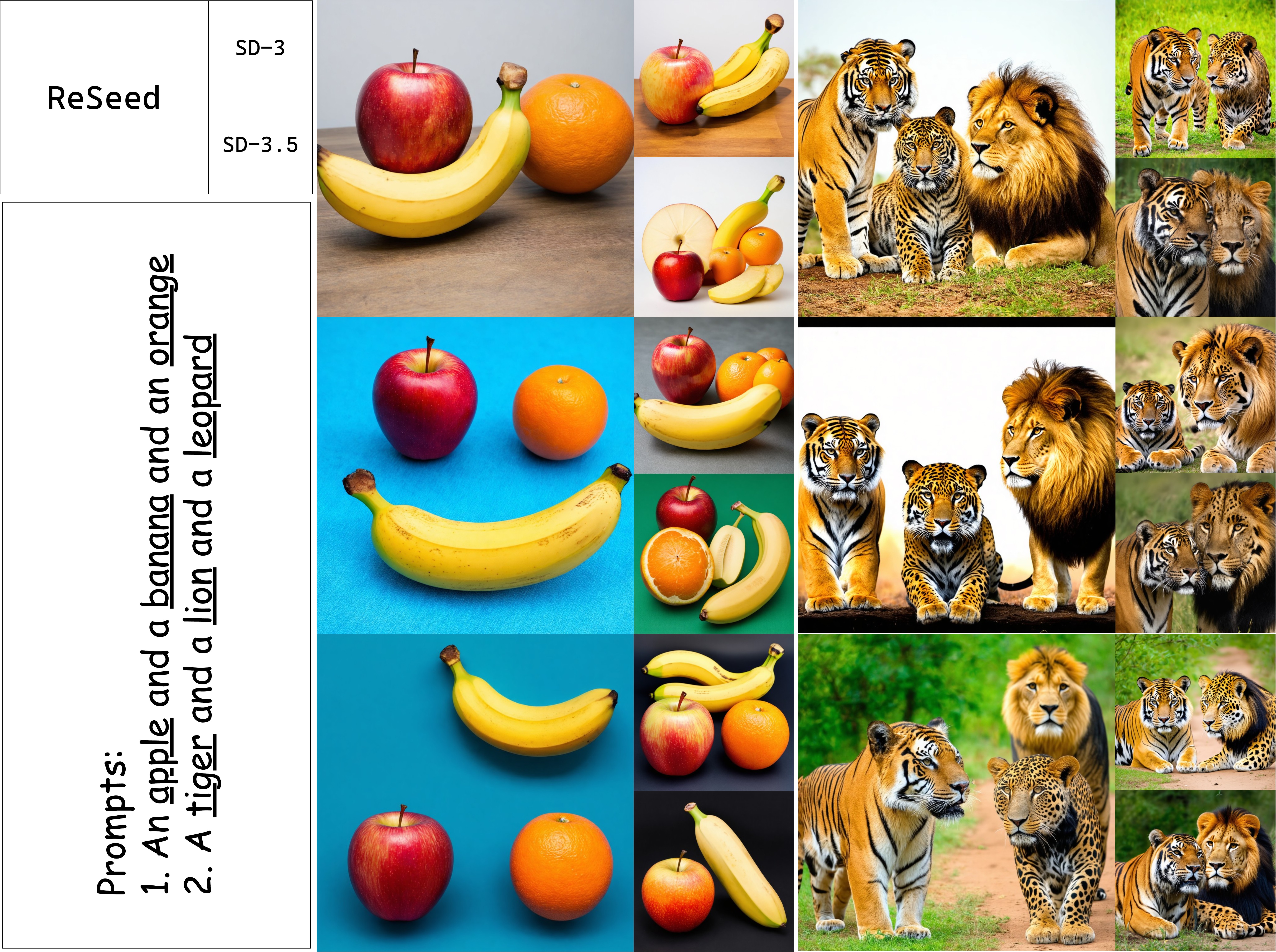}
\caption{Qualitative comparisons between ReSeed, vanilla SD-3-medium and SD-3.5-medium.}
\label{fig_6}
\end{figure}

For each pair $[\text{{p}}_{i}^{\text{D}}, \text{{p}}_{i}^{\text{L}}] \in \mathcal{R}$, the patch $\text{{p}}_{i}^{\text{D}}$ is replaced to its counterpart from the subject-specific latent $\text{{p}}_{i}^{\text{L}}$. Note that each replacement modifies a $(P\times P)$ region in the disentangled latent. Fig. \ref{fig_3} shows the process for a two subject composition, which can be extended to multiple subjects (see Fig. \ref{fig_5}). Unlike previous methods \cite{mao2023guided} that relocate features within a single latent for layout control, our approach, inspired by the cross-attention mechanism, injects semantically enriched regions from deliberately crafted external latents into a spatially disentangled latent. The modified noise ${\hat{\mathbf{z}}}_{T}$ is then used for the final image synthesis via the standard SD denoising, or together with other optimization strategies.

\section{Experiments}\label{sec4}
\subsection{Implementations and Baselines}
\begin{table}[!t]
\caption{ReSeed parameters used with each baseline.\label{table_1}}
\centering
\renewcommand{\arraystretch}{1.3}
\begin{tabular}{lccc}
\hline
\multicolumn{1}{c}{Base} & CoM & $t$ & $k$ \\ \hline
SD-1.4 & 15 & 10  & 8 \\
SD-2.1 & 5 & 10 & 10 \\ 
SD-3 & 4 & 10 & 10 \\ \hline
\end{tabular}
\end{table}

This study uses the standard SD-1.4, SD-2.1, and SD-3-medium T2I models as experimental baselines. The overall pipeline for ReSeed integrates Self-Cross guidance (for SD-1.4), and Conform (for SD-2.1) to guide the first half of the denoising process beyond the initial latent optimization. The hyperparameters for ReSeed, including the number of CoM iterations, partial denoising timesteps ($t$), and number of feature injection patches ($k$), are summarized in Table \ref{table_1}. ReSeed is evaluated against vanilla SD and five SOTA training-free algorithms: (1) Attend-and-Excite \cite{chefer2023attend}, (2) Conform \cite{meral2024conform}, (3) InitNO\footnote{InitNO is reported only on SD-1.4 as it underperforms on SD-2.1.} \cite{guo2024initno}, (4) T-SAM\footnote{T-SAM experiments are conducted on SD-1.5 as per original codebase.} \cite{kim2025text}, and (5) Self-Cross \cite{qiu2025self}. We find that our method consistently achieves superior performance on all benchmarks. Notably, InitNO is the only competitor to optimize the initial noise, however, ReSeed outperforms it by significant margins across most evaluated datasets. Please refer to the supplementary materials for further implementation details.

\begin{figure}[!t]
\centering
\includegraphics[width=\columnwidth]{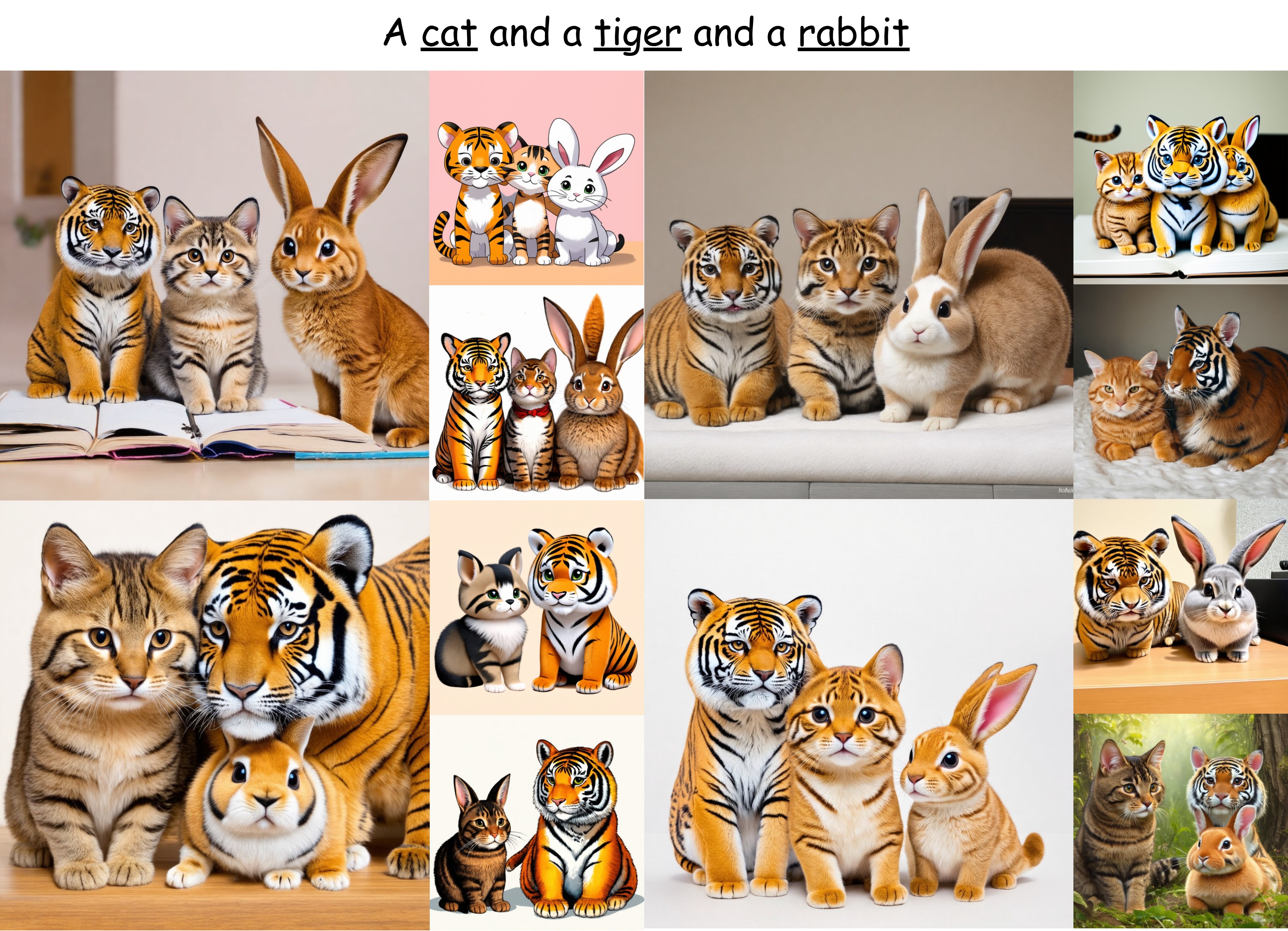}
\caption{Qualitative results of ReSeed using only partial denoising and feature injection, compared with vanilla SD-3-medium and SD-3.5-medium.}
\label{fig_7}
\end{figure}

\subsection{Datasets}
We adopt three datasets introduced in \cite{chefer2023attend} that target common failure modes of SD with Animal-Animal (A-A), Animal-Object (A-O), and Object-Object (O-O) compositions. In addition, we report results on the Similar Subjects Datasets (SSD-2 and SSD-3) \cite{qiu2025self}, featuring semantically related yet visually distinct subjects (e.g., \textit{dahlia} and \textit{sunflower}) which pose a particularly challenging setting to assess subject mixing. To test if CoM adversely affects spatial relationships, we include results on randomly sampled sets of 32 prompts from the 2D-Spatial (for SD-1.4) and 3D-Spatial (for SD-2.1) subsets of T2I-Compbench \cite{huang2025t2i}.\footnote{All prompts used are provided with code.} Although our experiments focus on these datasets, ReSeed is easily extendable for more complex and diverse prompts.

\begin{table*}[t]
\caption{Quantitative comparison of averaged TIFA-VQA, CLIP text-text, and HPSv2 scores. Best results are shown in \textbf{bold}, and second-best results are \underline{underlined}.\label{table_2}}
\centering
\renewcommand{\arraystretch}{1.3}
\begin{tabular}{lllcccccccccccc}
\hline
\multirow{2}{*}{Metric} & \multirow{2}{*}{Dataset} &  & \multicolumn{7}{c}{SD-1.4}                                                                    &  & \multicolumn{4}{c}{SD-2.1}                      \\ \cline{4-10} \cline{12-15} 
                        &                          &  & Base  & A-and-E    & Conform        & InitNO        & T-SAM & S-C            & Ours           &  & Base  & Conform        & S-C   & Ours           \\ \cline{1-2} \cline{4-10} \cline{12-15} 
\multirow{8}{*}{TIFA}   & A-A                      &  & 63.93 & 72.70      & 77.27          & 74.83         & 64.56 & {\underline{77.79}}    & \textbf{78.85} &  & -     & -              & -     & -              \\
                        & A-O                      &  & 79.67 & 91.32      & \textbf{94.65} & 92.36         & 87.29 & 93.14          & {\underline{93.34}}    &  & 87.95 & {\underline{92.99}}    & 90.39 & \textbf{93.09} \\
                        & O-O                      &  & 60.56 & 75.39      & \textbf{83.00} & 78.46         & 75.54 & 78.20          & {\underline{82.43}}    &  & 69.31 & \textbf{85.56} & 76.01 & {\underline{84.76}}    \\
                        & SSD-2                    &  & 49.47 & 50.30      & {\underline{52.57}}    & 50.70         & 49.68 & 52.48          & \textbf{52.87} &  & 50.60 & \textbf{54.42} & 53.85 & {\underline{54.03}}    \\
                        & SSD-3                    &  & 48.97 & 56.97      & 58.05          & 58.89         & 50.98 & {\underline{61.10}}    & \textbf{62.09} &  & 57.87 & {\underline{63.84}}    & 62.76 & \textbf{64.29} \\
                        & Sp-2D                    &  & 69.65 & 76.03      & 75.61          & 74.34         & 68.46 & {\underline{76.47}}    & \textbf{76.48} &  & -     & -              & -     & -              \\
                        & Sp-3D                    &  & -     & -          & -              & -             & -     & -              & -              &  & 72.38 & {\underline{77.56}}    & 75.38 & \textbf{78.62} \\
                        & (avg)                    &  & 62.04 & 70.45      & {\underline{73.53}}    & 71.60         & 66.09 & 73.20          & \textbf{74.34} &  & 67.62 & {\underline{74.87}}    & 71.68 & \textbf{74.96} \\ \cline{1-2} \cline{4-10} \cline{12-15} 
\multirow{8}{*}{CLIP}   & A-A                      &  & 76.5  & 80.6       & 81.9           & 82.2          & 76.5  & {\underline{84.2}}     & \textbf{84.8}  &  & -     & -              & -     & -              \\
                        & A-O                      &  & 79.2  & 83.0       & {\underline{84.6}}     & 84.1          & 83.3  & \textbf{84.7}  & \textbf{84.7}  &  & 82.9  & {\underline{84.3}}     & 83.7  & \textbf{85.1}  \\
                        & O-O                      &  & 76.4  & 81.1       & {\underline{82.0}}     & \textbf{82.3} & 80.6  & \textbf{82.3}  & 81.4           &  & 79.3  & \textbf{82.4}  & 79.3  & {\underline{81.8}}     \\
                        & SSD-2                    &  & 70.0  & 70.8       & 70.7           & 72.0          & 70.3  & {\underline{73.4}}     & \textbf{74.0}  &  & 73.0  & {\underline{73.7}}     & 73.4  & \textbf{75.5}  \\
                        & SSD-3                    &  & 70.8  & 73.0       & 73.1           & 74.5          & 71.3  & {\underline{75.8}}     & \textbf{76.5}  &  & 73.3  & {\underline{75.0}}     & 73.4  & \textbf{76.0}  \\
                        & Sp-2D                    &  & 79.2  & {\underline{81.3}} & \textbf{81.5}  & 80.9          & 78.6  & 81.0           & 80.7           &  & -     & -              & -     & -              \\
                        & Sp-3D                    &  & -     & -          & -              & -             & -     & -              & -              &  & \underline{81.1}  & \textbf{82.5}  & \underline{81.1}  & {\textbf{82.5}}     \\
                        & (avg)                    &  & 75.4  & 78.3       & 79.0           & 79.3          & 76.8  & {\underline{80.2}}     & \textbf{80.4}  &  & 77.9  & {\underline{79.6}}     & 78.2  & \textbf{80.2}  \\ \cline{1-2} \cline{4-10} \cline{12-15} 
\multirow{8}{*}{HPS}    & A-A                      &  & 27.12 & 27.86      & {\underline{28.30}}    & 27.49         & 26.64 & 28.25          & \textbf{28.34} &  & -     & -              & -     & -              \\
                        & A-O                      &  & 28.08 & 28.93      & 29.14          & 28.49         & 28.37 & \textbf{29.30} & {\underline{29.15}}    &  & 28.44 & {\underline{29.42}}    & 28.52 & \textbf{29.61} \\
                        & O-O                      &  & 28.34 & 29.10      & {\underline{29.44}}    & 28.83         & 28.47 & \textbf{29.54} & 29.25          &  & 28.98 & \textbf{29.71} & 28.74 & {\underline{29.57}}    \\
                        & SSD-2                    &  & 27.34 & 27.34      & \textbf{27.51} & 26.73         & 26.44 & 27.39          & {\underline{27.42}}    &  & 27.42 & {\underline{27.54}}    & 27.08 & \textbf{27.81} \\
                        & SSD-3                    &  & 27.12 & 27.15      & {\underline{27.44}}    & 26.73         & 26.39 & {\underline{27.44}}    & \textbf{27.59} &  & 27.27 & {\underline{27.54}}    & 27.29 & \textbf{27.83} \\
                        & Sp-2D                    &  & 28.76 & 29.27      & \textbf{29.69} & 28.83         & 28.27 & 29.35          & 29.15          &  & -     & -              & -     & -              \\
                        & Sp-3D                    &  & -     & -          & -              & -             & -     & -              & -              &  & 28.37 & {\underline{28.98}}    & 28.22 & \textbf{29.13} \\
                        & (avg)                    &  & 27.79 & 28.28      & \textbf{28.59} & 27.85         & 27.43 & {\underline{28.55}}    & 28.48          &  & 28.10 & {\underline{28.64}}    & 27.97 & \textbf{28.79} \\ \hline
\end{tabular}
\end{table*}

\subsection{Qualitative Analysis}
Fig. \ref{fig_5} presents a qualitative comparison between ReSeed and baseline methods, including SD-1.4/SD-2.1, Conform \cite{meral2024conform}, and Self-Cross \cite{qiu2025self}, using identical prompts and the same set of random seeds\footnote{Black-image NSFW outputs are discarded from quantitative analysis.}. In the first prompt, existing methods continue to struggle with subject neglect and incorrect attribute binding: Conform and Self-Cross often fail to render the \textit{crown} and incorrectly bind the color \textit{green} to unrelated objects. In contrast, our method which explicitly injects subject-specific semantics, renders all entities with a high fidelity and achieves accurate attribute bindings. The second and third rows highlight the challenge of subject mixing, particularly for semantically similar subjects. Both Conform and Self-Cross, on SD-1.4 and SD-2.1 backbones, often generate fused subjects (e.g., mixing a \textit{dahlia} with a \textit{sunflower}). By explicitly disentangling the subjects at the initial latent and promoting individual generation, our approach generates each subject with its characteristic semantics. The fourth prompt depicts a 3D spatial relationship. Prior methods produce cartoonish figures and misrepresent the relationship between the \textit{plate} and the \textit{boy} (i.e., \textit{boy} appears before \textit{plate}), whereas ReSeed correctly models the intended relationship. Notably, all prior baselines demonstrate suboptimal optimization in certain settings (see third and fourth rows, Fig. \ref{fig_5}), likely due to poor noise seeds; this also leads to visually similar outputs. Particularly, Self-Cross which utilizes InitNO for initial noise optimization, still remains susceptible to these misalignments, underscoring the challenge and impact of effective initial noise optimization.

Fig. \ref{fig_6} demonstrates that these compositional failures, including subject neglect and subject mixing, persist in recent diffusion backbones such as SD-3 and SD-3.5. When applied to SD-3, ReSeed shows substantial improvements in prompt adherence through initial noise optimization alone. Furthermore, Fig. \ref{fig_7} isolates the contribution of partial denoising and feature injection, showing that these components enhance compositional fidelity in scenarios where both baselines fail. For additional qualitative results, including direct comparisons between InitNO and our method without test-time guidance, please refer to the supplementary materials.

\subsection{Quantitative Analysis}
TIFA-VQA \cite{hu2023tifa} is used to provide a fine-grained assessment of T2I faithfulness under multi-attribute compositions, while CLIP text-text similarity measures global T2I alignment. Human preference choice is simulated using the HPSv2 \cite{wu2023human} benchmark. For each prompt, images are generated with a fixed set of 64 random seeds across all methods to ensure a fair comparison.

\textit{TIFA-VQA Scores:} Our implementation uses open-source models: Llama-2 \cite{touvron2023llama} as the LLM to generate questions, and BLIP \cite{li2022blip} as the VLM to answer them. As reported in Table \ref{table_2}, ReSeed consistently outperforms Self-Cross (paired with InitNO) on the SD-1.4 backbone across all datasets and achieves the best performance in most categories. In particular, on the most challenging benchmarks—SSD-2, SSD-3, Spatial-2D, and A-A—where other methods obtain the lowest scores, ReSeed achieves the best results. The largest improvement is seen on the highly challenging SSD-3 dataset, where ReSeed reaches 62.1\%, surpassing the previous-best method by 1\%. Performance gains over Self-Cross also extend to the less challenging A-O and O-O datasets, with improvements of 0.2\% and 4.23\%, respectively. These improvements generalize across diffusion backbones. As shown in Table \ref{table_2} and \ref{table_3}, ReSeed achieves the highest average performance on both SD-2.1 and SD-3/SD-3.5, demonstrating the robustness of our approach beyond a specific architecture. Collectively, these results indicate that ReSeed significantly improves compositional alignment and prompt fidelity while remaining complementary to existing guidance methods.

\textit{CLIP Text-Text Similarity:} Following \cite{chefer2023attend}, we generate BLIP captions for each image and compute their CLIP similarity with the corresponding prompt. The scores are averaged across all prompts to obtain the final score. ReSeed outperforms existing SOTA methods on the A-A, A-O, SSD-2, SSD-3, and Sp-3D datasets across both SD-1.4 and SD-2.1 backbones. Specially, ReSeed implemented on the SD-2.1 backbone surpasses both SD-3 and SD-3.5 on the SSD-2 and SSD-3 benchmarks. Furthermore, ReSeed consistently improves upon the vanilla SD-3 baseline solely based on initial noise optimization. On the O-O benchmark, ReSeed remains within 1\% of the best-performing method. This is attributed to CLIP’s bias toward dominant features \cite{abbasi2025clip} and its limited ability to capture fine-grained attributes (e.g., colors), making it less reliable for O-O prompts. Please refer to the supplementary materials for further discussion on these biases.

\begin{table}[t]
\caption{Quantitative results on SSD-2 and SSD-3 datasets using SD-3-medium and SD-3.5-medium. Best results are shown in \textbf{bold}.\label{table_3}}
\centering
\renewcommand{\arraystretch}{1.3}
\begin{tabular}{lcccc}
\hline
\multirow{2}{*}{Model} & \multicolumn{2}{c}{TIFA}      & \multicolumn{2}{c}{CLIP}      \\
                       & SSD-2         & SSD-3         & SSD-2         & SSD-3         \\ \hline
SD-3                   & 55.6          & 61.1          & 71.8          & 74.0          \\
SD-3.5                 & 56.0          & 61.6          & 72.1          & \textbf{75.1}          \\
Ours (SD-3)          & \textbf{56.9} & \textbf{62.0}          & \textbf{74.7}          & 74.1          \\ \hline
\end{tabular}
\end{table}

\begin{figure}[!t]
\centering
\includegraphics[width=3in]{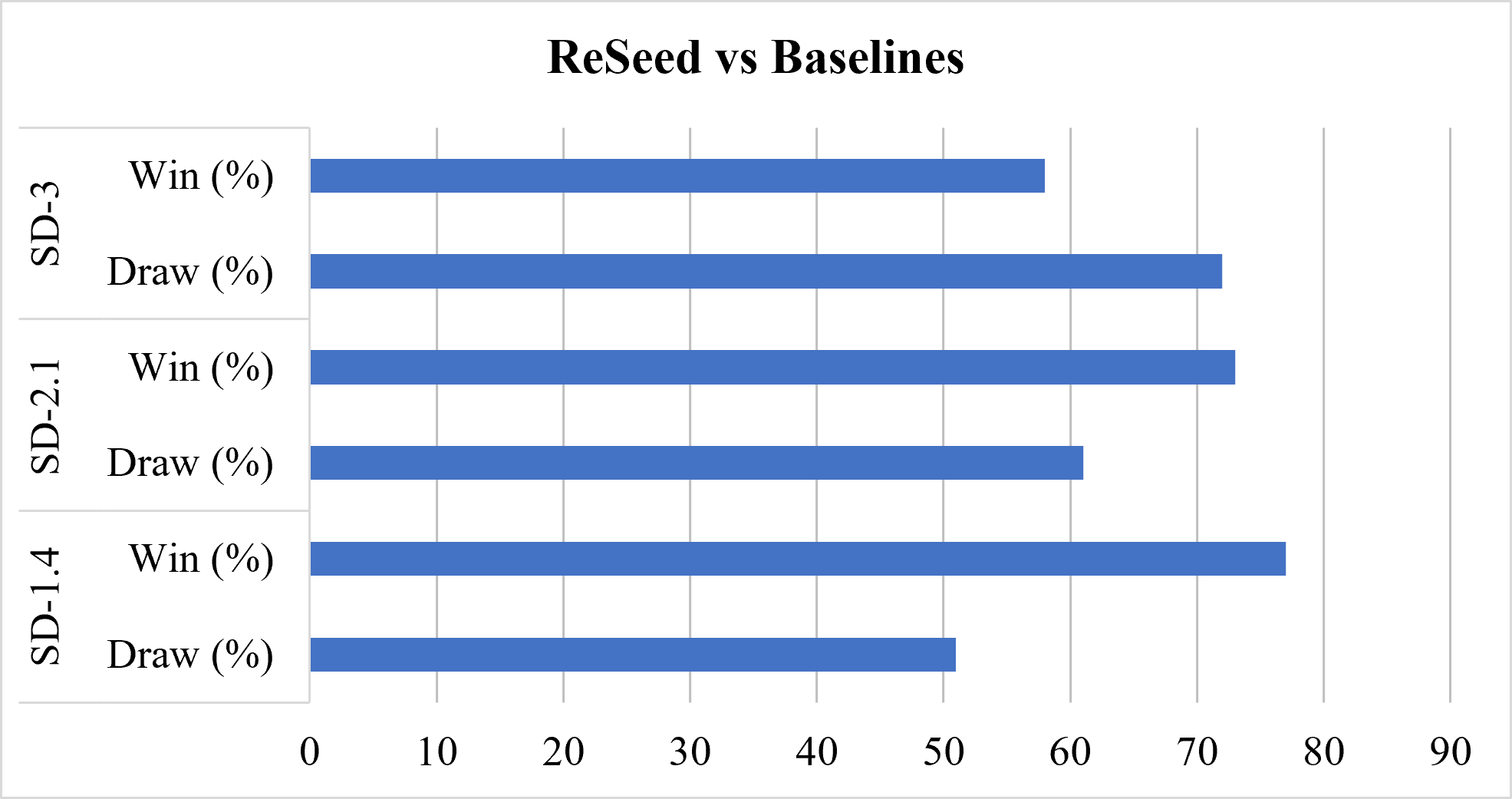}
\caption{Non-curated winning rates of ReSeed initializations (TIFA) against SD-1.4, SD-2.1, and SD-3.}
\label{fig_8}
\end{figure}

\begin{table}[!t]
\caption{Quantitative ablation study of ReSeed components. Average latency per image is reported, measured over the time taken to generate the complete ablation subset.\label{table_4}}
\centering
\renewcommand{\arraystretch}{1.3}
\begin{tabular}{llccccc}
\hline
Module & \multicolumn{1}{c}{} & 1 & 2 & 3 & 4 & 5 \\ \hline
CoM             &                      & $\times$      & \checkmark       & \checkmark       & \checkmark       & \checkmark       \\
Injection       &                      & $\times$      & $\times$      & \checkmark       & \checkmark       & \checkmark       \\
Denoising       &                      & $\times$      & $\times$      & $\times$      & \checkmark       & \checkmark       \\
Self-Cross      &                      & $\times$      & $\times$      & $\times$      & $\times$      & \checkmark       \\ \hline
TIFA-VQA        &                      & 70.24      & 79.56      & 79.73      & 81.48         & 85.73      \\
CLIP T-T        &                      & 78.03      & 81.67      & 81.92      & 82.85         & 84.28      \\
HPS             &                      & 27.88      & 28.59      & 28.56         & 28.76         & 28.86         \\
Latency (s)     &                      & 7.44       & 8.91       & 9.16       & 10.44      & 16.39      \\ \hline
\end{tabular}
\end{table}

\textit{HPSv2 Scores:} HPSv2 evaluates both alignment and visual aesthetics using a fine-tuned CLIP on a human-annotated dataset, enabling accurate prediction of human preferences on generated images. Since ReSeed explicitly modifies the initial noise latent, readers may question whether this alters the noise distribution in a way that degrades image quality. As shown in Table \ref{table_2}, ReSeed degrades slightly on the SD-1.4 backbone but performs within 0.07\% of Self-Cross, while achieving the highest HPSv2 scores on the SSD-3 and A-A datasets. On the SD-2.1 backbone, ReSeed attains the best scores on all datasets except O-O, and improves by an average of 0.15\% over the next best-performing method. Given that HPSv2 scores typically show small variations as noted in prior work \cite{wang2024information}, these gains are non-trivial. Overall, the results indicate that ReSeed improves image fidelity and aesthetics in addition to enhancing text–image alignment.

\subsection{Non-curated Seed Analysis}
Fig. \ref{fig_8} presents a non-curated evaluation of ReSeed’s seed optimization performance relative to the vanilla diffusion baselines. Under non-draw conditions, ReSeed achieves win rates of 77.0\%, 72.8\%, and 57.6\% on SD-1.4, SD-2.1, and SD-3, respectively. These results demonstrate consistent improvements across three generations of diffusion models, highlighting the effectiveness and broad applicability of the proposed noise initialization strategy.

\begin{figure}[!t]
\centering
\includegraphics[width=\columnwidth]{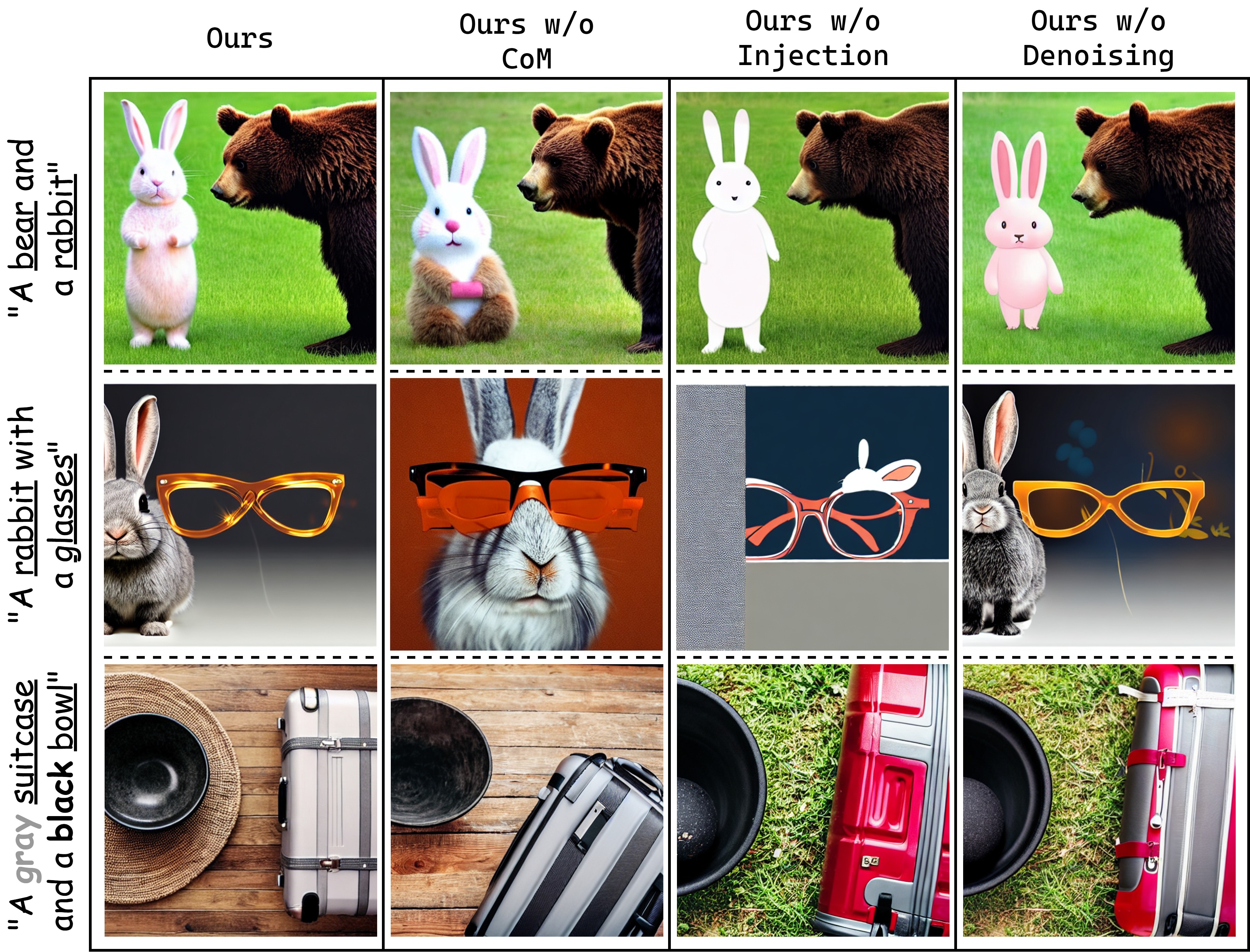}
\caption{Qualitative ablation study of ReSeed components.}
\label{fig_9}
\end{figure}

\subsection{Ablation Study}
\begin{figure*}[t]
    \centering
    \includegraphics[scale=0.57]{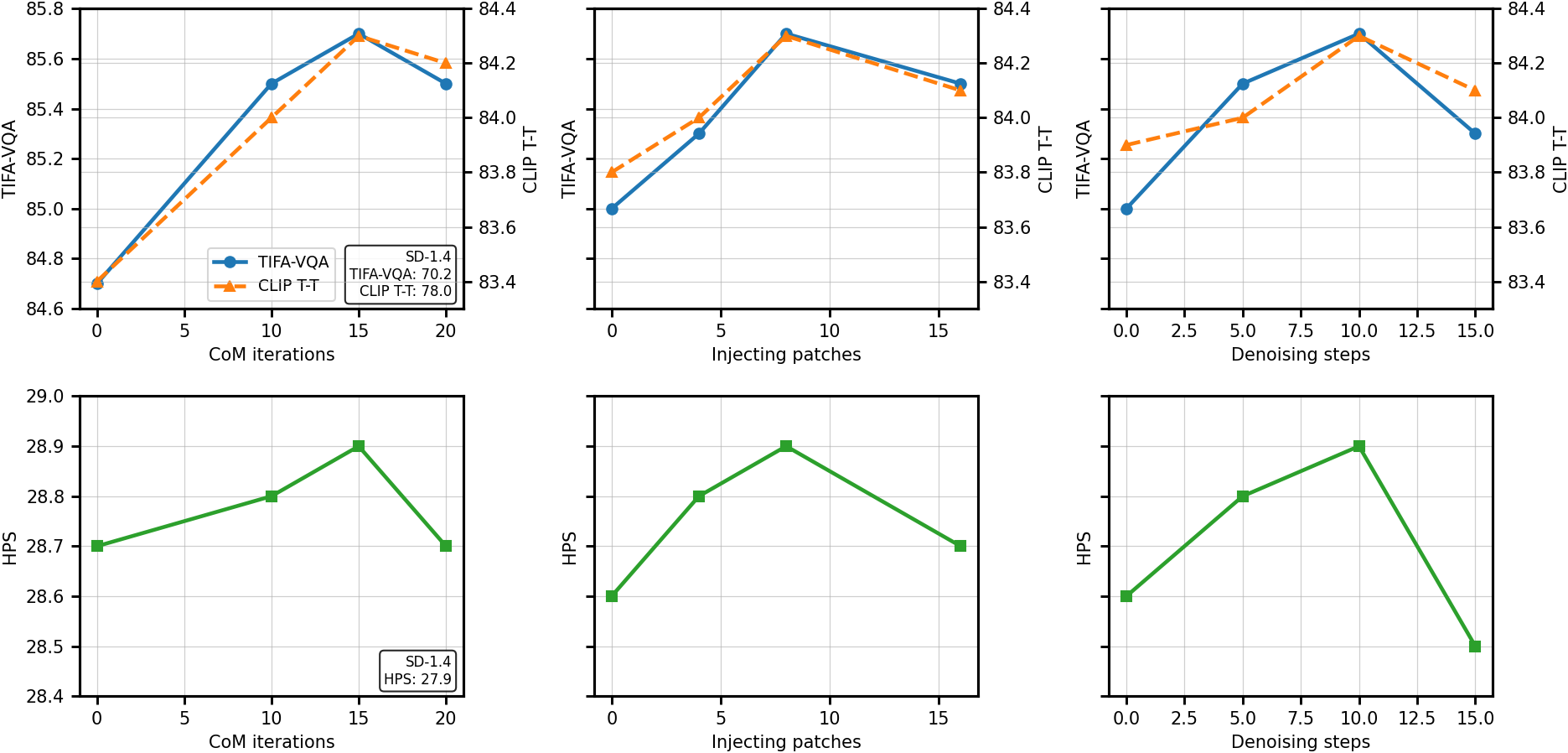}
    \caption{Variations in TIFA-VQA, CLIP text–text, and HPS results on the ablation subset under different hyperparameter settings.}
    \label{fig_10}
\end{figure*}

The ablation study is conducted on a randomly sampled subset of 32 prompts, evenly drawn from the A-A, A-O, and O-O datasets. Fig. \ref{fig_9} and Table \ref{table_4} presents qualitative and quantitative ablations of individual model components, respectively. Fig. \ref{fig_10} illustrates the impact of different parameter variations on alignment metrics.

\textit{Impact of CoM Loss:} The CoM loss is introduced to mitigate subject mixing in the initial latent. As shown in test case 2 (see Table \ref{table_4}), integrating this loss into the vanilla SD pipeline yields improvements of 9.32\% and 3.64\% in TIFA and CLIP metrics, respectively. Similarly, it enhances the image quality as reflected by the 0.71\% increase in HPS. Among all individual modules, CoM contributes the largest gains across all metrics, with a modest latency expense of 1.5 seconds relative to the vanilla model. Qualitatively, ablating the CoM loss leads to subject mixing, where semantics associated with the \textit{bear} token erroneously attend to regions of the \textit{rabbit}. In contrast, CoM suppresses such attention leakage. As illustrated in Fig. \ref{fig_10}, varying the number of CoM iterations generates the largest fluctuations in TIFA and CLIP scores among all ablated parameters. Empirically, setting iterations to 15 gives the best results: insufficient iterations result in subject overlap, whereas excessive iterations push subjects out of image.

\textit{Impact of Feature Injection:} Semantic feature injection is designed to reinforce subject semantics in the initial latent, with the goal of improving both subject fidelity and attribute binding. When applied without subject-aware partial denoising in test 3 (see Table \ref{table_4}), this component yields modest improvements of 0.17\% and 0.25\% in TIFA-VQA and CLIP scores, respectively, while HPS remains largely unchanged, with a drop of 0.03\% likely due to features being injected from noisy latents. This component also incurs a latency overhead of 0.25 seconds. Qualitatively, as illustrated in Fig. \ref{fig_9}, this ablation exhibits failures such as incorrect attribute binding (“\textit{gray suitcase}” → red) and subject neglect (“\textit{rabbit with a glasses}” → only glasses). In comparison, the full pipeline correctly renders all entities. As shown in Fig. \ref{fig_10}, increasing the number of injected patches from 0 to 8 results in notable improvements in alignment metrics; however, excessive injection distorts the latent distribution and introduces visual artifacts. This is reflected in the degradation of evaluation metrics, most notably on the HPS benchmark.

\textit{Impact of Partial Denoising:} Subject-aware partial denoising aims to produce latents with sufficient semantic information as effective sources for feature injection. In Table \ref{table_4} test 4, combining this module with semantic feature injection results in consistent improvements across all three metrics, with gains of 1.75\%, 0.93\%, and 0.2\% in TIFA-VQA, CLIP T-T, and HPS, respectively. This comes at the cost of a 1.28 second increase in per-image inference time. We further examine the role of partially denoised latents as sources for feature injection by replacing them with InitNO \cite{guo2024initno}-optimized latents. This substitution leads to noticeable performance degradation, with drops of 0.51\% and 0.02\% in TIFA and CLIP scores, respectively, indicating that InitNO latents are sub-optimal for semantic injection in this setting. Qualitatively, omitting partial denoising before injection reduces subject fidelity (e.g., cartoonish \textit{rabbit}) and renders incorrect attribute bindings (e.g., red \textit{suitcase}). As shown in Fig. \ref{fig_10}, extracting latents after 10 denoising steps yields optimal performance: earlier latents lack sufficient semantic content and contain mostly noise, while later latents contain overly denoised semantics that disrupt the initial latent distribution and introduce artifacts, as reflected by the decline in HPS.

\section{Conclusion}
This study investigated how the initial noise affects compositional failures in T2I generation such as subject mixing, subject neglect, and incorrect attribute binding. Our findings reveal that these issues arise in early denoising stages due to entangled subject representations and insufficient semantic information. To address this, we proposed ReSeed, a training-free pipeline that optimizes the initial noise for faithful T2I synthesis. ReSeed consists of three core processes: (1) initial latent spatial disentanglement, (2) subject-aware partial denoising, and (3) semantic feature injection, designed to address subject mixing and subject neglect. Unlike existing approaches, ReSeed directly edits the latent, improving semantic alignment and subject fidelity for both good and bad seeds. Furthermore, the subject-aware partial denoising scheme helps overcome the limitations of text encoders in multi-subject settings.

Future work will explore the extension of the ReSeed framework to broader generative tasks beyond T2I synthesis. For instance, ReSeed could be used to control object attributes such as size through patch injection, or to transfer action-related biases of subjects from one latent representation to another. Prior studies \cite{abbasi2025clip} suggest that subject token attention might follow a hierarchy based on the order of appearance in the prompt; adapting ReSeed to dynamically model such patterns is a promising direction. Furthermore, instead of injecting features at a single timestep, leveraging information across multiple timesteps may improve  generation fidelity and enable more fine-grained control.

\bibliographystyle{IEEEtran}
\bibliography{references}

@inproceedings{rombach2022high,
  title={High-resolution image synthesis with latent diffusion models},
  author={Rombach, Robin and Blattmann, Andreas and Lorenz, Dominik and Esser, Patrick and Ommer, Bj{\"o}rn},
  booktitle={Proceedings of the IEEE/CVF conference on computer vision and pattern recognition},
  pages={10684--10695},
  year={2022}
}

@article{podell2023sdxl,
  title={Sdxl: Improving latent diffusion models for high-resolution image synthesis},
  author={Podell, Dustin and English, Zion and Lacey, Kyle and Blattmann, Andreas and Dockhorn, Tim and M{\"u}ller, Jonas and Penna, Joe and Rombach, Robin},
  journal={arXiv preprint arXiv:2307.01952},
  year={2023}
}

@inproceedings{radford2021learning,
  title={Learning transferable visual models from natural language supervision},
  author={Radford, Alec and Kim, Jong Wook and Hallacy, Chris and Ramesh, Aditya and Goh, Gabriel and Agarwal, Sandhini and Sastry, Girish and Askell, Amanda and Mishkin, Pamela and Clark, Jack and others},
  booktitle={International conference on machine learning},
  pages={8748--8763},
  year={2021},
  organization={PmLR}
}

@inproceedings{qiu2025self,
  title={Self-Cross Diffusion Guidance for Text-to-Image Synthesis of Similar Subjects},
  author={Qiu, Weimin and Wang, Jieke and Tang, Meng},
  booktitle={Proceedings of the Computer Vision and Pattern Recognition Conference},
  pages={23528--23538},
  year={2025}
}

@article{chefer2023attend,
  title={Attend-and-excite: Attention-based semantic guidance for text-to-image diffusion models},
  author={Chefer, Hila and Alaluf, Yuval and Vinker, Yael and Wolf, Lior and Cohen-Or, Daniel},
  journal={ACM transactions on Graphics (TOG)},
  volume={42},
  number={4},
  pages={1--10},
  year={2023},
  publisher={ACM New York, NY, USA}
}

@article{marioriyad2024attention,
  title={Attention Overlap Is Responsible for The Entity Missing Problem in Text-to-image Diffusion Models!},
  author={Marioriyad, Arash and Banayeeanzade, Mohammadali and Abbasi, Reza and Rohban, Mohammad Hossein and Baghshah, Mahdieh Soleymani},
  journal={arXiv preprint arXiv:2410.20972},
  year={2024}
}

@inproceedings{guo2024initno,
  title={Initno: Boosting text-to-image diffusion models via initial noise optimization},
  author={Guo, Xiefan and Liu, Jinlin and Cui, Miaomiao and Li, Jiankai and Yang, Hongyu and Huang, Di},
  booktitle={Proceedings of the IEEE/CVF Conference on Computer Vision and Pattern Recognition},
  pages={9380--9389},
  year={2024}
}

@inproceedings{liu2022compositional,
  title={Compositional visual generation with composable diffusion models},
  author={Liu, Nan and Li, Shuang and Du, Yilun and Torralba, Antonio and Tenenbaum, Joshua B},
  booktitle={European conference on computer vision},
  pages={423--439},
  year={2022},
  organization={Springer}
}

@inproceedings{meral2024conform,
  title={Conform: Contrast is all you need for high-fidelity text-to-image diffusion models},
  author={Meral, Tuna Han Salih and Simsar, Enis and Tombari, Federico and Yanardag, Pinar},
  booktitle={Proceedings of the IEEE/CVF Conference on Computer Vision and Pattern Recognition},
  pages={9005--9014},
  year={2024}
}

@inproceedings{mao2024lottery,
  title={The lottery ticket hypothesis in denoising: Towards semantic-driven initialization},
  author={Mao, Jiafeng and Wang, Xueting and Aizawa, Kiyoharu},
  booktitle={European Conference on Computer Vision},
  pages={93--109},
  year={2024},
  organization={Springer}
}

@inproceedings{xu2025good,
  title={Good seed makes a good crop: Discovering secret seeds in text-to-image diffusion models},
  author={Xu, Katherine and Zhang, Lingzhi and Shi, Jianbo},
  booktitle={2025 IEEE/CVF Winter Conference on Applications of Computer Vision (WACV)},
  pages={3024--3034},
  year={2025},
  organization={IEEE}
}

@inproceedings{li2024enhancing,
  title={Enhancing compositional text-to-image generation with reliable random seeds},
  author={Li, Shuangqi and Le, Hieu and Xu, Jingyi and Salzmann, Mathieu},
  booktitle={The Thirteenth International Conference on Learning Representations},
  year={2024}
}

@inproceedings{tao2022df,
  title={Df-gan: A simple and effective baseline for text-to-image synthesis},
  author={Tao, Ming and Tang, Hao and Wu, Fei and Jing, Xiao-Yuan and Bao, Bing-Kun and Xu, Changsheng},
  booktitle={Proceedings of the IEEE/CVF conference on computer vision and pattern recognition},
  pages={16515--16525},
  year={2022}
}

@article{ho2020denoising,
  title={Denoising diffusion probabilistic models},
  author={Ho, Jonathan and Jain, Ajay and Abbeel, Pieter},
  journal={Advances in neural information processing systems},
  volume={33},
  pages={6840--6851},
  year={2020}
}

@inproceedings{nichol2021improved,
  title={Improved denoising diffusion probabilistic models},
  author={Nichol, Alexander Quinn and Dhariwal, Prafulla},
  booktitle={International conference on machine learning},
  pages={8162--8171},
  year={2021},
  organization={PMLR}
}

@article{dhariwal2021diffusion,
  title={Diffusion models beat gans on image synthesis},
  author={Dhariwal, Prafulla and Nichol, Alexander},
  journal={Advances in neural information processing systems},
  volume={34},
  pages={8780--8794},
  year={2021}
}

@article{song2020denoising,
  title={Denoising diffusion implicit models},
  author={Song, Jiaming and Meng, Chenlin and Ermon, Stefano},
  journal={arXiv preprint arXiv:2010.02502},
  year={2020}
}

@article{xu2024semi,
  title={Semi-implicit denoising diffusion models (siddms)},
  author={Xu, Yanwu and Gong, Mingming and Xie, Shaoan and Wei, Wei and Grundmann, Matthias and Batmanghelich, Kayhan and Hou, Tingbo},
  journal={Advances in neural information processing systems},
  volume={36},
  pages={17383},
  year={2024}
}

@inproceedings{duan2023optimal,
  title={Optimal linear subspace search: Learning to construct fast and high-quality schedulers for diffusion models},
  author={Duan, Zhongjie and Wang, Chengyu and Chen, Cen and Huang, Jun and Qian, Weining},
  booktitle={Proceedings of the 32nd ACM International Conference on Information and Knowledge Management},
  pages={463--472},
  year={2023}
}

@article{ho2022classifier,
  title={Classifier-free diffusion guidance},
  author={Ho, Jonathan and Salimans, Tim},
  journal={arXiv preprint arXiv:2207.12598},
  year={2022}
}

@inproceedings{esser2024scaling,
  title={Scaling rectified flow transformers for high-resolution image synthesis},
  author={Esser, Patrick and Kulal, Sumith and Blattmann, Andreas and Entezari, Rahim and M{\"u}ller, Jonas and Saini, Harry and Levi, Yam and Lorenz, Dominik and Sauer, Axel and Boesel, Frederic and others},
  booktitle={Forty-first international conference on machine learning},
  year={2024}
}

@article{betker2023improving,
  title={Improving image generation with better captions},
  author={Betker, James and Goh, Gabriel and Jing, Li and Brooks, Tim and Wang, Jianfeng and Li, Linjie and Ouyang, Long and Zhuang, Juntang and Lee, Joyce and Guo, Yufei and others},
  journal={Computer Science. https://cdn. openai. com/papers/dall-e-3. pdf},
  volume={2},
  number={3},
  pages={8},
  year={2023}
}

@inproceedings{fan2024prompt,
  title={Prompt optimizer of text-to-image diffusion models for abstract concept understanding},
  author={Fan, Zezhong and Li, Xiaohan and Nag, Kaushiki and Fang, Chenhao and Biswas, Topojoy and Xu, Jianpeng and Achan, Kannan},
  booktitle={Companion Proceedings of the ACM Web Conference 2024},
  pages={1530--1537},
  year={2024}
}

@article{wang2024discrete,
  title={On discrete prompt optimization for diffusion models},
  author={Wang, Ruochen and Liu, Ting and Hsieh, Cho-Jui and Gong, Boqing},
  journal={arXiv preprint arXiv:2407.01606},
  year={2024}
}

@inproceedings{li2024promptist,
  title={PROMPTIST: Automated prompt optimization for text-to-image synthesis},
  author={Li, WeiJie and Wang, Jin and Zhang, Xuejie},
  booktitle={CCF international conference on natural language processing and Chinese computing},
  pages={295--306},
  year={2024},
  organization={Springer}
}

@inproceedings{dahary2024yourself,
  title={Be yourself: Bounded attention for multi-subject text-to-image generation},
  author={Dahary, Omer and Patashnik, Or and Aberman, Kfir and Cohen-Or, Daniel},
  booktitle={European Conference on Computer Vision},
  pages={432--448},
  year={2024},
  organization={Springer}
}

@article{feng2023layoutgpt,
  title={Layoutgpt: Compositional visual planning and generation with large language models},
  author={Feng, Weixi and Zhu, Wanrong and Fu, Tsu-jui and Jampani, Varun and Akula, Arjun and He, Xuehai and Basu, Sugato and Wang, Xin Eric and Wang, William Yang},
  journal={Advances in Neural Information Processing Systems},
  volume={36},
  pages={18225--18250},
  year={2023}
}

@article{lian2023llm,
  title={Llm-grounded diffusion: Enhancing prompt understanding of text-to-image diffusion models with large language models},
  author={Lian, Long and Li, Boyi and Yala, Adam and Darrell, Trevor},
  journal={arXiv preprint arXiv:2305.13655},
  year={2023}
}

@article{zhou2025maskdiffusion,
  title={Maskdiffusion: Boosting text-to-image consistency with conditional mask},
  author={Zhou, Yupeng and Zhou, Daquan and Wang, Yaxing and Feng, Jiashi and Hou, Qibin},
  journal={International Journal of Computer Vision},
  volume={133},
  number={5},
  pages={2805--2824},
  year={2025},
  publisher={Springer}
}

@inproceedings{mao2023guided,
  title={Guided image synthesis via initial image editing in diffusion model},
  author={Mao, Jiafeng and Wang, Xueting and Aizawa, Kiyoharu},
  booktitle={Proceedings of the 31st ACM International Conference on Multimedia},
  pages={5321--5329},
  year={2023}
}

@inproceedings{everaert2024exploiting,
  title={Exploiting the signal-leak bias in diffusion models},
  author={Everaert, Martin Nicolas and Fitsios, Athanasios and Bocchio, Marco and Arpa, Sami and S{\"u}sstrunk, Sabine and Achanta, Radhakrishna},
  booktitle={Proceedings of the IEEE/CVF Winter Conference on Applications of Computer Vision},
  pages={4025--4034},
  year={2024}
}

@inproceedings{chen2024find,
  title={Find: Fine-tuning initial noise distribution with policy optimization for diffusion models},
  author={Chen, Changgu and Yang, Libing and Yang, Xiaoyan and Chen, Lianggangxu and He, Gaoqi and Wang, Changbo and Li, Yang},
  booktitle={Proceedings of the 32nd ACM International Conference on Multimedia},
  pages={6735--6744},
  year={2024}
}

@inproceedings{ronneberger2015u,
  title={U-net: Convolutional networks for biomedical image segmentation},
  author={Ronneberger, Olaf and Fischer, Philipp and Brox, Thomas},
  booktitle={International Conference on Medical image computing and computer-assisted intervention},
  pages={234--241},
  year={2015},
  organization={Springer}
}

@inproceedings{bao2024separate,
  title={Separate-and-enhance: Compositional finetuning for text-to-image diffusion models},
  author={Bao, Zhipeng and Li, Yijun and Singh, Krishna Kumar and Wang, Yu-Xiong and Hebert, Martial},
  booktitle={ACM SIGGRAPH 2024 Conference Papers},
  pages={1--10},
  year={2024}
}

@inproceedings{hu2023tifa,
  title={Tifa: Accurate and interpretable text-to-image faithfulness evaluation with question answering},
  author={Hu, Yushi and Liu, Benlin and Kasai, Jungo and Wang, Yizhong and Ostendorf, Mari and Krishna, Ranjay and Smith, Noah A},
  booktitle={Proceedings of the IEEE/CVF International Conference on Computer Vision},
  pages={20406--20417},
  year={2023}
}

@article{touvron2023llama,
  title={Llama 2: Open foundation and fine-tuned chat models},
  author={Touvron, Hugo and Martin, Louis and Stone, Kevin and Albert, Peter and Almahairi, Amjad and Babaei, Yasmine and Bashlykov, Nikolay and Batra, Soumya and Bhargava, Prajjwal and Bhosale, Shruti and others},
  journal={arXiv preprint arXiv:2307.09288},
  year={2023}
}

@inproceedings{li2022blip,
  title={Blip: Bootstrapping language-image pre-training for unified vision-language understanding and generation},
  author={Li, Junnan and Li, Dongxu and Xiong, Caiming and Hoi, Steven},
  booktitle={International conference on machine learning},
  pages={12888--12900},
  year={2022},
  organization={PMLR}
}

@inproceedings{abbasi2025clip,
  title={CLIP Under the Microscope: A Fine-Grained Analysis of Multi-Object Representation},
  author={Abbasi, Reza and Nazari, Ali and Sefid, Aminreza and Banayeeanzade, Mohammadali and Rohban, Mohammad Hossein and Baghshah, Mahdieh Soleymani},
  booktitle={Proceedings of the Computer Vision and Pattern Recognition Conference},
  pages={9308--9317},
  year={2025}
}

@article{brack2023sega,
  title={Sega: Instructing text-to-image models using semantic guidance},
  author={Brack, Manuel and Friedrich, Felix and Hintersdorf, Dominik and Struppek, Lukas and Schramowski, Patrick and Kersting, Kristian},
  journal={Advances in Neural Information Processing Systems},
  volume={36},
  pages={25365--25389},
  year={2023}
}

@inproceedings{liao2022text,
  title={Text to image generation with semantic-spatial aware gan},
  author={Liao, Wentong and Hu, Kai and Yang, Michael Ying and Rosenhahn, Bodo},
  booktitle={Proceedings of the IEEE/CVF conference on computer vision and pattern recognition},
  pages={18187--18196},
  year={2022}
}

@inproceedings{samuel2024generating,
  title={Generating images of rare concepts using pre-trained diffusion models},
  author={Samuel, Dvir and Ben-Ari, Rami and Raviv, Simon and Darshan, Nir and Chechik, Gal},
  booktitle={Proceedings of the AAAI Conference on Artificial Intelligence},
  volume={38},
  number={5},
  pages={4695--4703},
  year={2024}
}

@article{kang2025clip,
  title={Is CLIP ideal? No. Can we fix it? Yes!},
  author={Kang, Raphi and Song, Yue and Gkioxari, Georgia and Perona, Pietro},
  journal={arXiv preprint arXiv:2503.08723},
  year={2025}
}

@inproceedings{xie2025smartclip,
  title={SmartCLIP: Modular Vision-language Alignment with Identification Guarantees},
  author={Xie, Shaoan and Lingjing, Lingjing and Zheng, Yujia and Yao, Yu and Tang, Zeyu and Xing, Eric P and Chen, Guangyi and Zhang, Kun},
  booktitle={Proceedings of the Computer Vision and Pattern Recognition Conference},
  pages={29780--29790},
  year={2025}
}

@inproceedings{kim2025text,
  title={Text embedding is not all you need: Attention control for text-to-image semantic alignment with text self-attention maps},
  author={Kim, Jeeyung and Esmaeili, Erfan and Qiu, Qiang},
  booktitle={Proceedings of the Computer Vision and Pattern Recognition Conference},
  pages={8031--8040},
  year={2025}
}

@article{huang2025t2i,
  title={T2i-compbench++: An enhanced and comprehensive benchmark for compositional text-to-image generation},
  author={Huang, Kaiyi and Duan, Chengqi and Sun, Kaiyue and Xie, Enze and Li, Zhenguo and Liu, Xihui},
  journal={IEEE Transactions on Pattern Analysis and Machine Intelligence},
  year={2025},
  publisher={IEEE}
}

@article{wu2023human,
  title={Human preference score v2: A solid benchmark for evaluating human preferences of text-to-image synthesis},
  author={Wu, Xiaoshi and Hao, Yiming and Sun, Keqiang and Chen, Yixiong and Zhu, Feng and Zhao, Rui and Li, Hongsheng},
  journal={arXiv preprint arXiv:2306.09341},
  year={2023}
}

@article{wang2024information,
  title={Information Theoretic Text-to-Image Alignment},
  author={Wang, Chao and Franzese, Giulio and Finamore, Alessandro and Gallo, Massimo and Michiardi, Pietro},
  journal={arXiv preprint arXiv:2405.20759},
  year={2024}
}

\clearpage

\twocolumn[
\begin{@twocolumnfalse}
\begin{center}
    {\large\bfseries Bad Seeds to Faithful Images - Noise Backstepping for Compositional T2I Alignment}

    \vspace{0.5em}
    {\large --Supplementary Material--}
\end{center}
\vspace{1em}
\end{@twocolumnfalse}
]

\section*{A. Additional Details}\label{app_a}
\subsection*{Extended Loss Function}
For prompts containing three or more subjects, $\mathcal{L}_{\operatorname{CoM}}$ (Eq. 5) can be extended by computing the area of the polygon formed by CoMs of each subject’s cross-attention map.
\setcounter{equation}{7}
\begin{equation}
\mathcal{L}_{\operatorname{CoM}}\left(A_{\text{ca}}^{1}, \dots, A_{\text{ca}}^{N}\right)=-\text{Area}(\mathcal{P}),
\end{equation}
where $\mathcal{P}$ is the polygon formed by the CoMs of $N$ subjects.

\subsection*{ReSeed Algorithm}
Algorithm \ref{alg1} outlines the ReSeed pipeline. Our method operates exclusively at the first denoising timestep, and is compatible with both initial noise optimization methods \cite{guo2024initno} and test-time optimization methods including \cite{chefer2023attend, meral2024conform, qiu2025self}, for enhanced performance.

\begin{algorithm}[!t]
\caption{T2I Alignment with ReSeed}
\DontPrintSemicolon
\SetAlgoLined
    \KwRequire{Pre-trained T2I diffusion model $\operatorname{SD}(\cdot)$, \\
    text prompt $y$ and subject token set $\mathcal{Y}$, \\ 
    Iteration threshold: $\tau_{\text{COM}}, \tau_{\text{steps}}$.}
    \KwResult{Generated image $\textbf{x}$.}
        Initialize $\mathbf{z}_T\sim\mathcal{N}(0,1), t\gets{\rm T}$\;
        $\_,A_{\text{ca}}\gets{\rm \operatorname{SD}}\ (\mathbf{z}_T,y,t)$\;
        \For{$i=1$  \KwTo \upshape $\tau_{\text{COM}}$}{
            Calculate $\mathcal{L}_{\operatorname{CoM}}$ (Eq. 5) \CommentR{Latent disentangling}
            ${\widetilde{\mathbf{z}}}_T\gets{\rm SGD}\ (\mathcal{L}_{\operatorname{CoM}})$\;
            $\_,A_{\text{ca}}\gets{\rm \operatorname{SD}}\ ({\widetilde{\mathbf{z}}}_T,y,t)$\;
        }
        \For{$y_i\in \mathcal{Y}$}{
            $\mathbf{z}_t^{y_i}\gets{\rm \mathbf{z}_T}$ \CommentR{Partial denoising}
            \For{$t=1$  \KwTo \upshape $\tau_{\text{steps}}$}{
                $\mathbf{z}_t^{y_i}\gets{\rm \operatorname{SD}}\ (\mathbf{z}_t^{y_i},y_i,t)$ (Eq. 6)\;
            }
            $\mathcal{T}^{\text{L}} \leftarrow \operatorname{Top-k}\left(\mathbf{z}_t^{y_i}, y_i, k\right), \mathcal{T}^{\text{D}} \leftarrow \operatorname{Top-k}\left({\widetilde{\mathbf{z}}}_T, y_i, k\right)$\;
            % Extract $\mathcal{T}^{\text{L}} \gets{\rm \mathbf{z}_t}, \mathcal{T}^{\text{D}} \gets{\rm \widetilde{\mathbf{z}}}_T$ (Eq. \ref{swap_1})\;
            \For {\upshape $\mathrm{\text{{p}}_{i}^{L}} \in \mathcal{T}^{\text{L}}, \mathrm{\text{{p}}_{i}^{D}} \in \mathcal{T}^{\text{D}}$}{
                $\widetilde{\mathbf{z}}_T(\mathrm{\text{{p}}_{i}^{D}})\gets{\rm \mathbf{z}_t^{y_i}(\mathrm{\text{{p}}_{i}^{L}})}$ (Eq. 7) \CommentR{Patch injection}
            }
        }
        ${\hat{\mathbf{z}}}_{T}\gets{\widetilde{\mathbf{z}}_T}$\;   
    $\textbf{x}, \_, \gets{\rm \operatorname{SD}}\ ({\hat{\mathbf{z}}}_{T},y,t) \ \text{or}\ \operatorname{Other} \ ({\hat{\mathbf{z}}}_{T},y,t)$ \CommentR{Main denoising loop}
    \Return{\upshape \textbf{x}}\;
     \label{alg1}
\end{algorithm}

\subsection*{Implementation Details}
We adopt the official SD-1.4, SD-2.1, SD-3-Medium, and SD-3.5-Medium T2I models. SD-1.4 uses a CLIP ViT-L/14 text encoder, SD-2.1 uses an OpenCLIP ViT-H/14 text encoder, while SD-3-Medium and SD-3.5-Medium uses a combination of OpenCLIP-ViT/G, CLIP-ViT/L and T5-xxl text encoders. For SD-1.4, cross-attention maps are extracted at a resolution of $16 \times 16$ with a patch size $P=4$, followed by Gaussian smoothing using a $3\times3$ kernel with ($\sigma=0.5$). For SD-2.1, cross-attention maps are extracted at a resolution of $24 \times 24$, maintaining the patch size. For SD-3 runs we utilize the image-text attention maps between latent image tokens and text tokens in place of conventional cross-attention maps. Classifier-free guidance (CFG) \cite{ho2022classifier} is applied with a guidance scale of 7.5 for SD-1.4 and SD-2.1 over 50 inference steps ($T=50$). For SD-3, we use a guidance scale of 4.5 with 28 inference steps. Target subject tokens are identified from the length of the tokenized prompt. For partial denoising, we employ the corresponding pre-trained diffusion model to independently denoise each subject for a pre-determined number of timesteps. The same initial latent is shared between the main denoising process and all per-subject denoising to prevent out-of-distribution artifacts. All SD-1.4 experiments, including ablation studies, were conducted on a single NVIDIA RTX 4090 GPU (24 GB). Experiments involving SD-2.1, and SD-3 backbones were performed on a single NVIDIA A100 GPU (80 GB).

We evaluate ReSeed on public datasets where each prompt includes a conjunction of two or more subject tokens. During prompt decomposition, we extract each noun along with its preceding token to get subject spans. For instance, the prompt “\textit{a green glasses and a black crown}” becomes “\textit{green glasses}” and “\textit{black crown}”. Although this is tailored to the datasets used in our study, the pipeline is flexible and can be easily extended to support other prompt formats.

\subsection*{TIFA-VQA Setup}
\setcounter{figure}{10}
\begin{figure}[!t]
    \centering
    \includegraphics[width=\columnwidth]{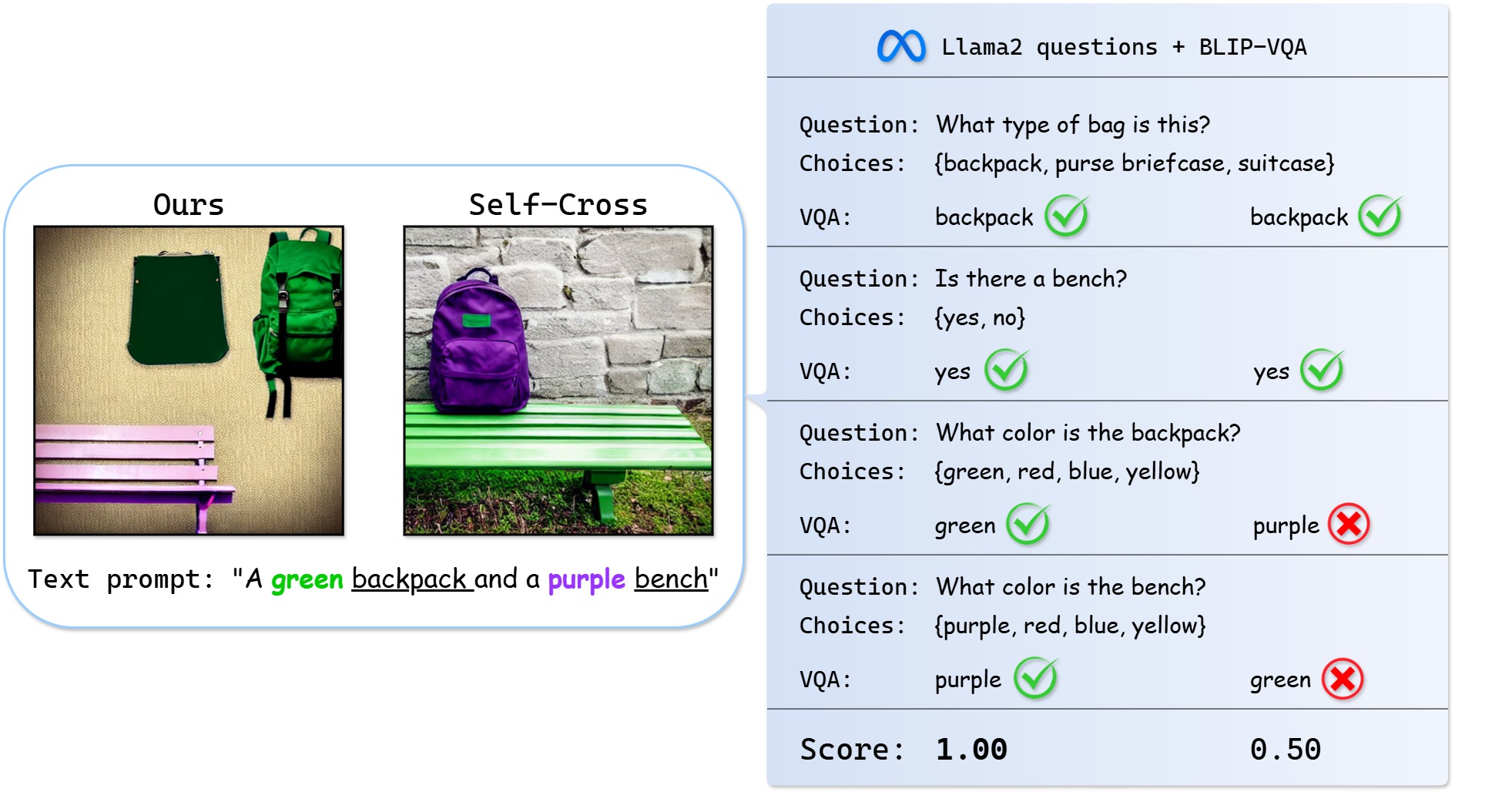}
    \caption{Example of TIFA score computation illustrated using two images generated by ReSeed (left) and Self-Cross (right) using the same prompt and seed. Llama-2 generates multiple-choice questions based on the prompt, and BLIP answers them using the image. The final TIFA score is the average across all questions.}
    \label{fig_11}
\end{figure}
We use TIFA-VQA to assess fine-grained T2I alignment in concepts such as objects, animals, and colors, which closely align with our datasets. For each prompt, an LLM (LLaMA-2) generates multiple-choice questions and reference answers based on the detected concepts. These questions are answered by a VQA model (BLIP), using the generated image. Fig. \ref{fig_11} shows an example comparing an output from Self-Cross and ReSeed on an Object-Object (O-O) prompt. For clarity, this example has been simplified; in practice, the number of questions varies with the concepts present in the prompt. Overall, TIFA provides an accurate evaluation of T2I faithfulness.
\setcounter{table}{4}
\begin{table*}[t]
\caption{Additional quantitative results of averaged TIFA-VQA and CLIP Text-Text scores. Best results are shown in \textbf{bold}.\label{table_5}}
\centering
\renewcommand{\arraystretch}{1.3}
\begin{tabular}{llcccclcccc}
\hline
\multirow{2}{*}{Model} &  & \multicolumn{4}{c}{TIFA-VQA}                                      &  & \multicolumn{4}{c}{CLIP T-T}                        \\ \cline{3-6} \cline{8-11} 
                       &  & A-A            & A-O            & O-O            & SSD-2          &  & A-A           & A-O           & O-O           & SSD-2         \\ \hline
Stable Diffusion-1.4   &  & 63.93          & 79.67          & 60.56          & 49.47          &  & 76.5          & 79.2          & 76.4          & 70.0          \\
+ InitNO               &  & 70.70          & 87.97          & 70.77          & 48.95          &  & 80.9          & 82.4          & \textbf{80.3} & 71.6          \\
+ ReSeed          &  & \textbf{72.05} & \textbf{89.94} & \textbf{73.36} & \textbf{50.05} &  & \textbf{81.7} & \textbf{83.5} & 79.9          & \textbf{72.0} \\ \hdashline
Attend-and-Excite      &  & 72.70          & 91.32          & 75.39          & 50.30          &  & 80.6          & 83.0          & 81.1          & 70.8          \\
+ InitNO               &  & 74.83          & 92.36          & \textbf{78.46} & 50.70          &  & 82.2          & 84.1          & \textbf{82.3} & 72.0          \\
+ ReSeed          &  & \textbf{76.32} & \textbf{92.42} & 70.58          & \textbf{51.58} &  & \textbf{83.2} & \textbf{84.2} & 75.6          & \textbf{72.8} \\ \hdashline
Self-Cross             &  & 77.85          & 92.83          & 80.71          & 52.55          &  & 83.2          & 84.6          & 82.0          & 72.3          \\
+ InitNO               &  & 77.79          & 93.14          & 78.20          & 52.48          &  & 84.2          & \textbf{84.7} & \textbf{82.3} & 73.4          \\
+ ReSeed          &  & \textbf{78.85} & \textbf{93.34} & \textbf{82.43} & \textbf{52.87} &  & \textbf{84.8} & \textbf{84.7} & 81.4          & \textbf{74.0} \\ \hline
\end{tabular}
\end{table*}
Unlike the standard TIFA setup \cite{hu2023tifa}, we remove the question filtering step, which is responsible for filtering redundant questions (e.g., multiple queries about the same subject). We observed that this filtering can also discard complimentary questions that capture different aspects. For instance, the questions:
\begin{enumerate}
\item Is there a suitcase? 

Choices: \{\textbf{yes}, no\}
\item What type of luggage is this? 

Choices: \{\textbf{suitcase}, backpack, briefcase, purse\}
\end{enumerate}
both target the same object but evaluate different failures: subject neglect and subject mixing. Therefore, we retain all LLM generated questions without filtering. This change is applied to all methods and does not introduce bias, since the worst-case is redundancy.

\subsection*{Limitations of ReSeed}
\begin{figure}[!t]
    \centering
    \includegraphics[width=\columnwidth]{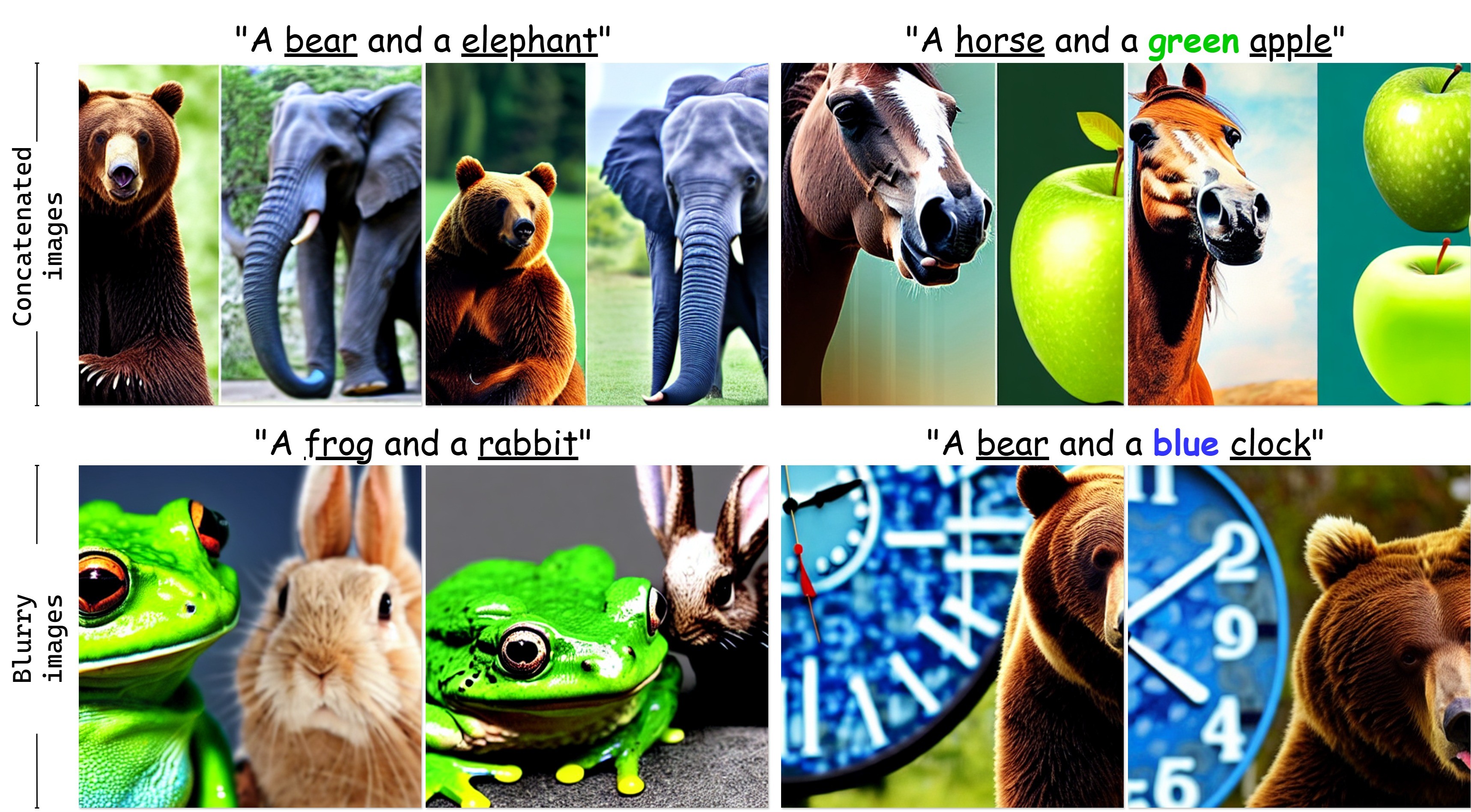}
    \caption{Representative failure cases of ReSeed. ReSeed occasionally produces (1) concatenated outputs or (2) blurry generations. The subject tokens considered by ReSeed are \underline{underlined}, and the attributes used by ReSeed are shown in \textbf{color}.}
    \label{fig_12}
\end{figure}
ReSeed operates only at the initial noise stage, and is combined with existing test-time methods to optimize the consequent denoising process. While ReSeed mitigates issues like subject mixing and neglect, and improves subject fidelity to produce realistic images, it can still produce unsatisfactory results, including concatenated or blurry images. Similar failure cases are also observed in InitNO and Self-Cross. Some representative cases are shown in Fig. \ref{fig_12}. We assume that concatenated images (see top row Fig. \ref{fig_12}) can be alleviated using a dynamic CoM loss or layout guidance paired with an appropriate test-time optimization method. To address blurriness (see bottom row Fig. \ref{fig_12}), future work could explore the aggregation of attention maps at multiple resolutions, and their coordination between several immediate timesteps to preserve the finer details.

\begin{figure}[!t]
    \centering
    \includegraphics[width=3in]{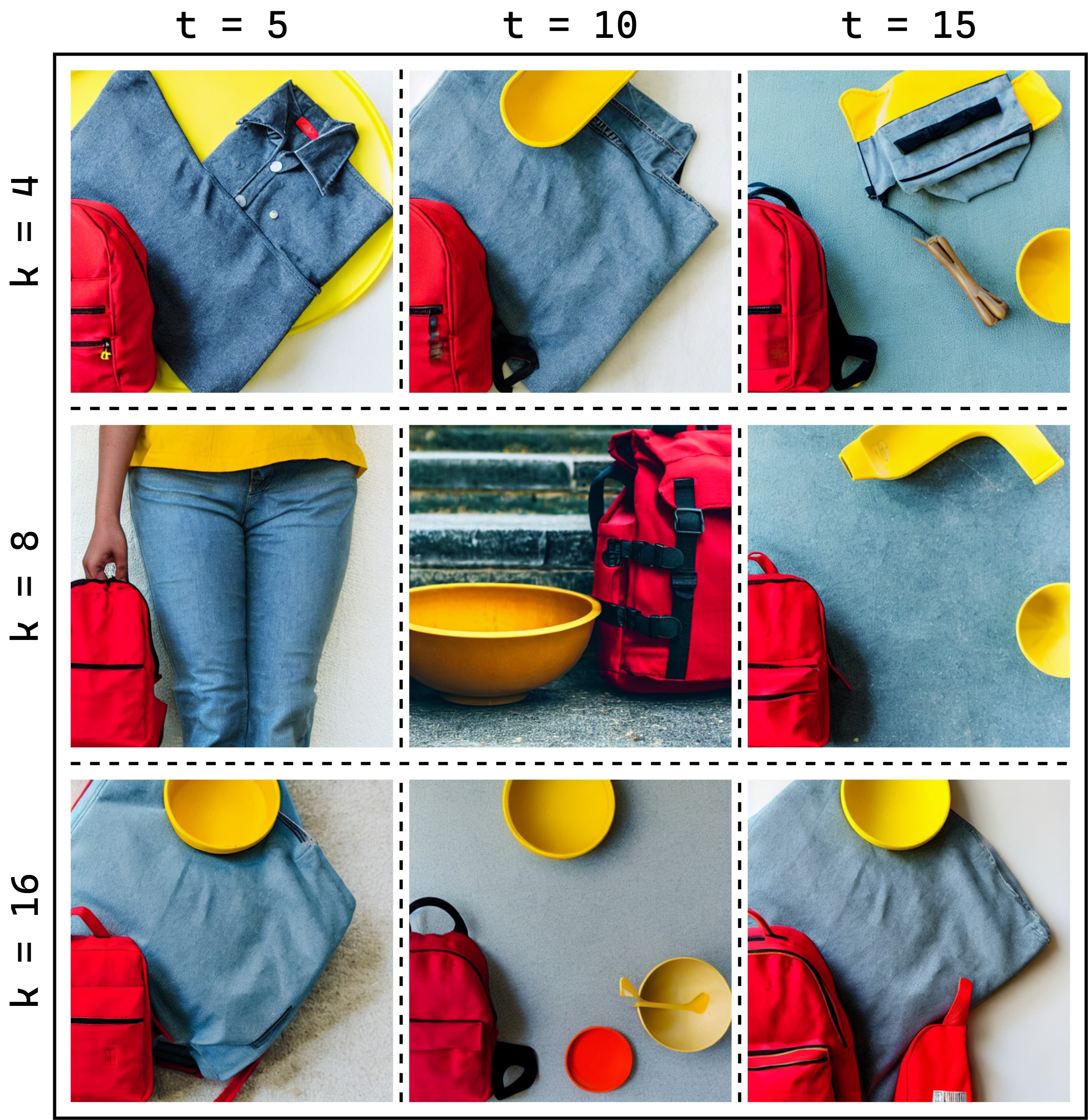}
    \caption{Visualizing the impact of different parameters in semantic feature injection.}
    \label{fig_13}
\end{figure}

\section*{B. Additional Experiments}\label{app_b}
\subsection*{Variations of Semantic Feature Injection}
Fig. \ref{fig_13} illustrates the effect of varying semantic feature injection parameters, specifically, the timestep of extracting partially denoised latents ($t$) and the number of injection patches ($k$). Early timesteps ($t=5$) lack sufficient semantic cues, leading to weak feature transfer and incomplete subject generation. Similarly, using too few patches ($k=4$) leads to incomplete feature transfer, often causing subject neglect. This trade-off can be somewhat mitigated by balancing the parameters, i.e., using higher timesteps with fewer patches, or lower timesteps with more patches. However, higher $t$ or $k$ values risk introducing artifacts by pushing the latent to out-of-distribution or by injecting redundant semantics. We find that moderate settings ($t=10, k=8$) strike the best balance. Notably, the number of patches play a more significant role compared to the timestep (see last row Fig. \ref{fig_13}), as with higher patch $k$ the model still generates both subjects even at lower timesteps despite synthesizing random objects sharing similar attributes. The latter is due to excessive information.

\subsection*{Quantitative Results}
Apart from ReSeed, InitNO \cite{guo2024initno} is the only prominent method that explicitly optimizes the initial noise during test time. To compare their effectiveness, both methods are evaluated with Vanilla SD, Attend-and-Excite \cite{chefer2023attend}, and Self-Cross \cite{qiu2025self} across four datasets using the SD-1.4 backbone. Results are reported in Table \ref{table_5}.

ReSeed consistently outperforms InitNO and corresponding baselines in terms of TIFA across all datasets. The largest gain is observed in the O-O category, where ReSeed combined with Self-Cross improves TIFA by 4.2\% over InitNO. CLIP scores further show that ReSeed achieves comparable or better performance than InitNO across most datasets with the exception of the O-O category, where performance remains within 1\% of the best. This is due to limitations of CLIP; additional discussion on CLIP limitations is provided below.

\subsection*{Biases of CLIP Text-Text Similarity}
\begin{figure}[!t]
    \centering
    \includegraphics[width=3in]{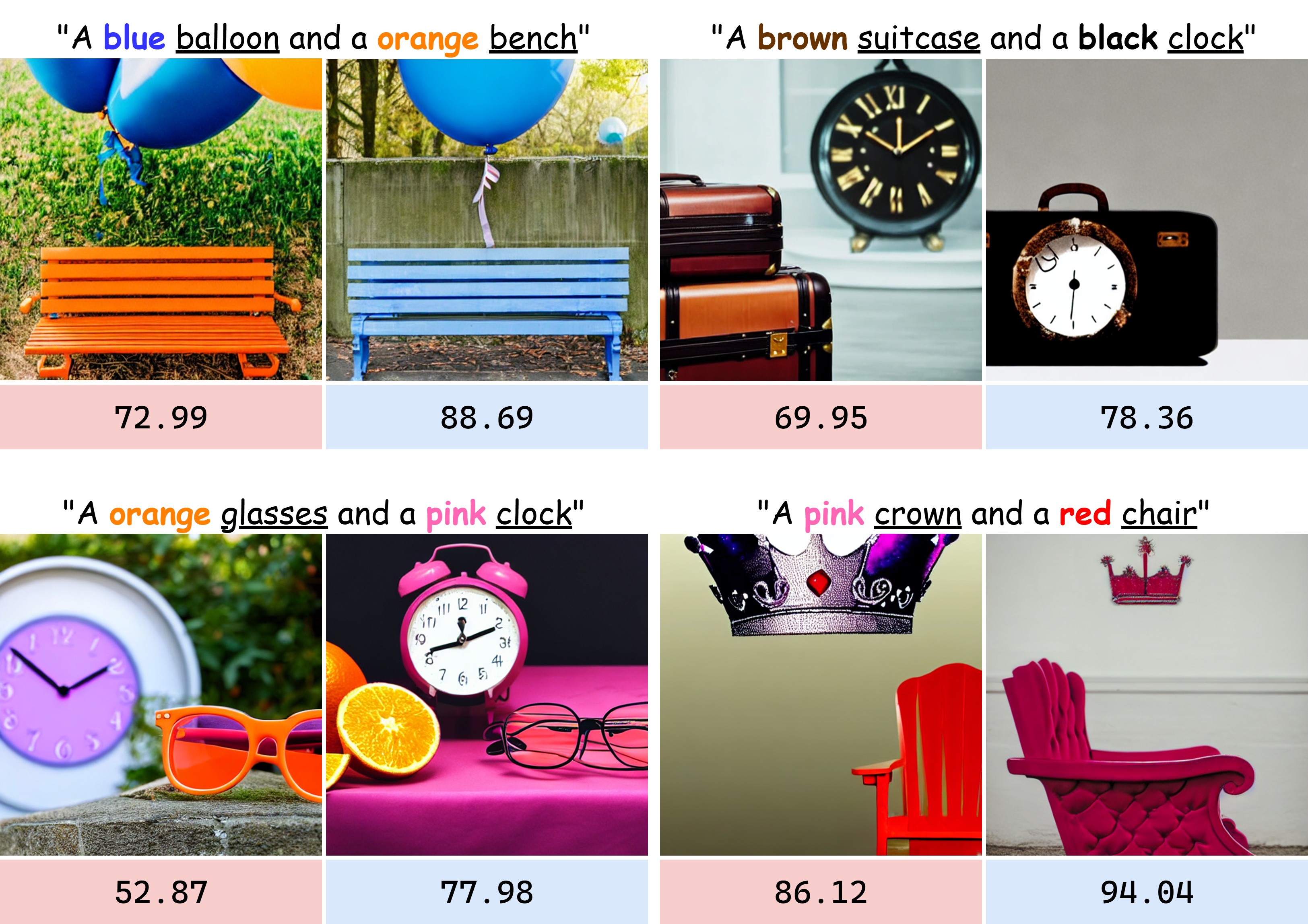}
    \caption{CLIP text–text similarity scores for images generated with ReSeed (left) and Self-Cross (right). While it captures high-level alignment for salient subjects, these scores overlook finer attributes making them less reliable for evaluating faithfulness in O-O settings.}
    \label{fig_14}
\end{figure}
ReSeed achieves SOTA results in the O-O dataset on the TIFA benchmark, yet shows a small drop in CLIP text-text similarity, still remaining within 1\% of the best model i.e., Self-Cross. Despite this, it outperforms the vanilla SD across all categories. We find that CLIP similarity, while effective under most, is unreliable for evaluating the faithfulness in O-O compositions. Specifically, CLIP often produce high scores when the correct subjects are present, even with incorrect attributes that are misaligned with the prompt. Fig. \ref{fig_14} illustrates a few examples in which our method (on the left) generates more faithful images than Self-Cross (on the right) using the same prompts and random seeds. However, for all these images, the CLIP score assigned to ours is significantly lower compared to Self-Cross. As pointed out in prior studies \cite{abbasi2025clip, kang2025clip}, this behavior comes from CLIP's bias toward salient features in the image and its limited ability to capture more fine-grained attributes such as colors which are present in the O-O class. To conclude, our study relies on the more suitable TIFA benchmark to evaluate the T2I faithfulness in the O-O dataset.

\subsection*{Qualitative Results}
\begin{figure}[!t]
    \centering
    \includegraphics[width=\columnwidth]{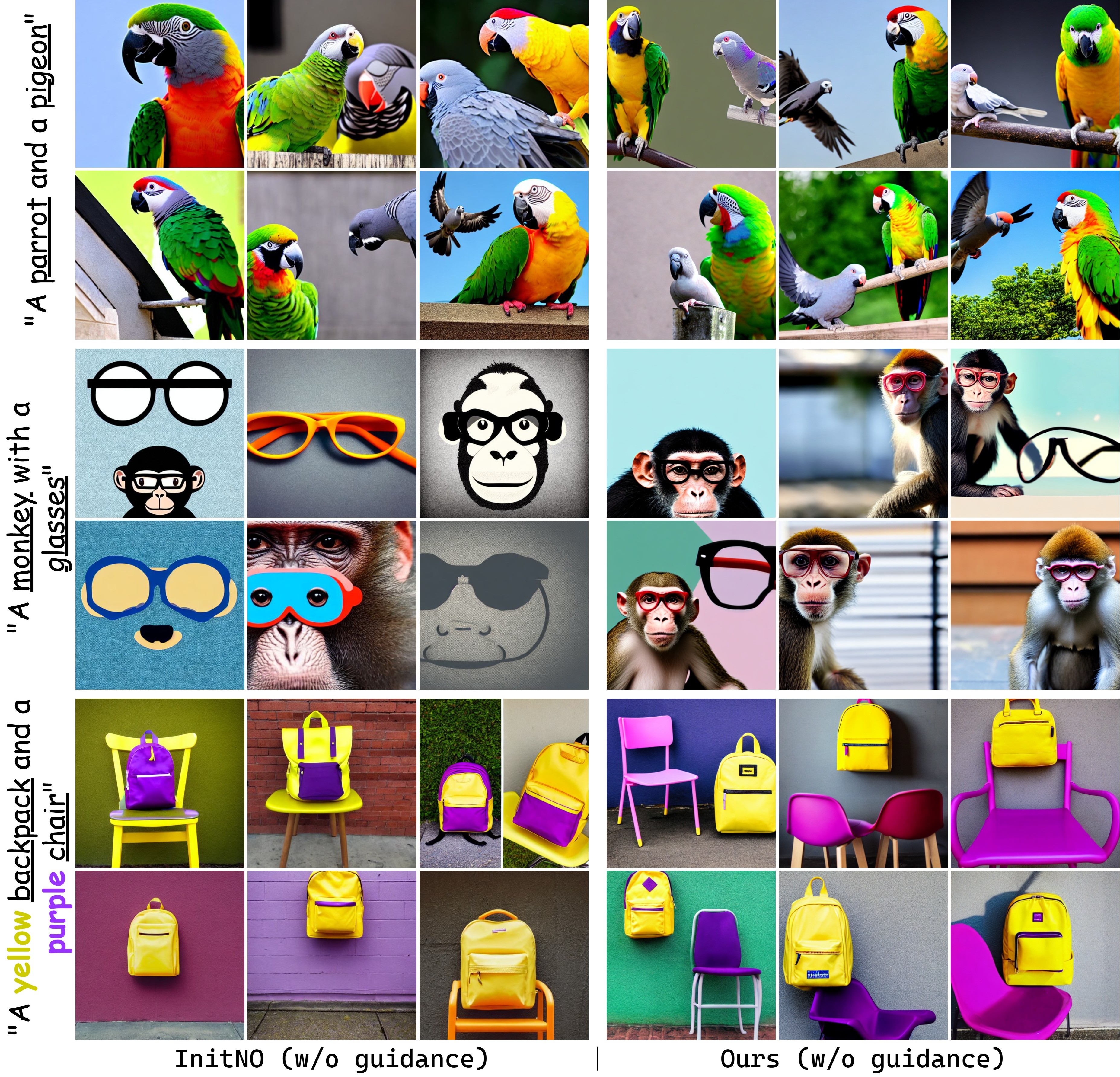}
    \caption{Additional qualitative comparison between ReSeed (ours) and InitNO \cite{guo2024initno} without test-time guidance on SD-1.4. This comparison isolates the effect of the initial latent. For each prompt, four images per method are generated using an identical set of random seeds. Subject tokens considered by both methods are \underline{underlined}, while attribute tokens used by ReSeed are shown in \textbf{color}. ReSeed produces more faithful and higher-fidelity generations compared to InitNO.}
    \label{fig_15}
\end{figure}

\begin{figure*}[!t]
    \centering
    \includegraphics[scale=0.105]{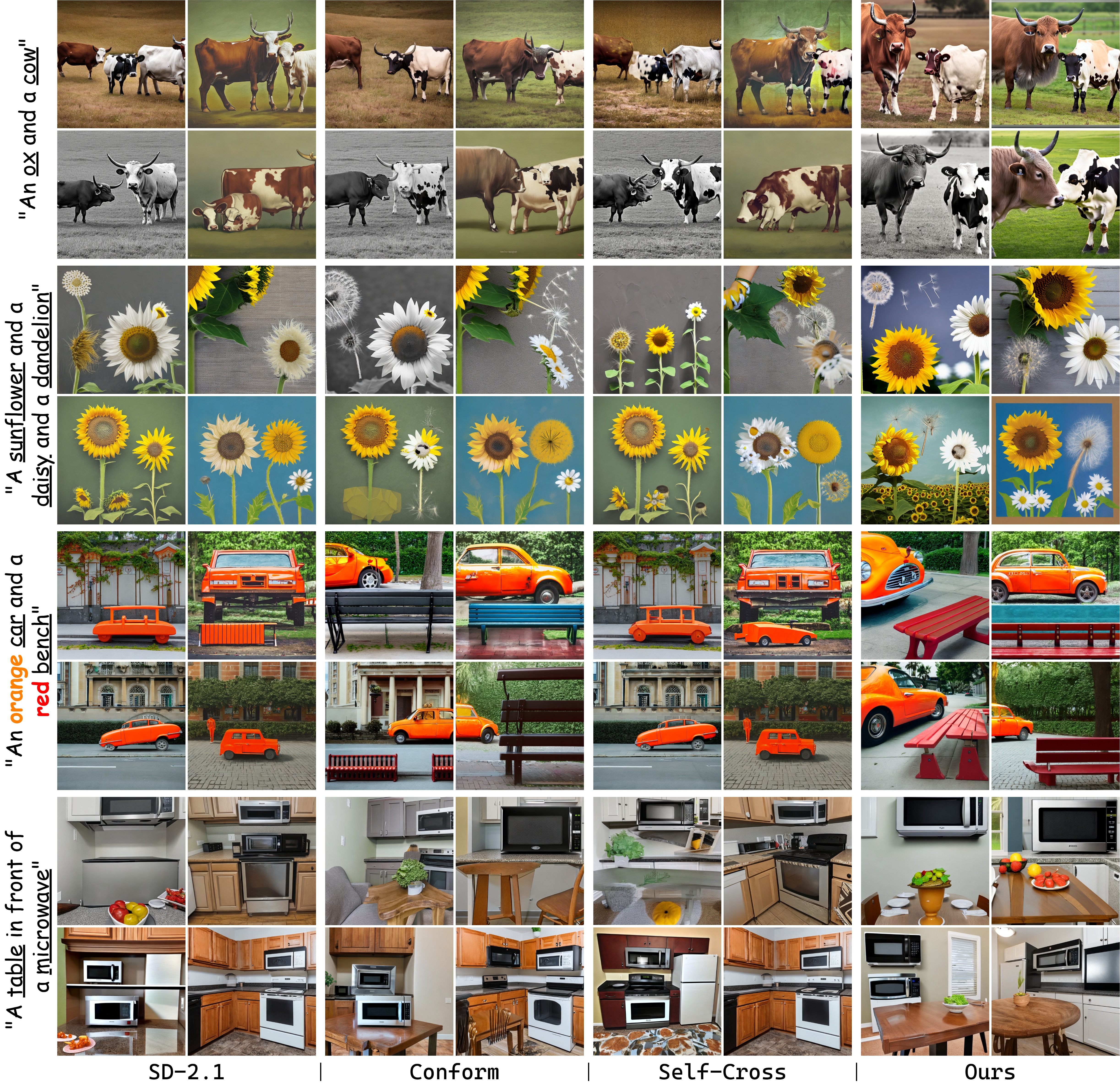}
    \caption{Qualitative comparison between ReSeed (ours), SD-2.1, Conform \cite{meral2024conform}, and Self-Cross \cite{qiu2025self}. For each prompt, we show four images per method generated by the same set of random seeds. The subject tokens considered by all methods are \underline{underlined}, and the attributes used by ReSeed are shown in \textbf{color}.}
    \label{fig_16}
\end{figure*}

Additional qualitative comparisons are provided in Fig. \ref{fig_15} and \ref{fig_16}.

\end{document}